%% file: main.tex
\documentclass[10pt,twocolumn,letterpaper]{article}

\usepackage{cvpr}

\input{preamble}

\definecolor{cvprblue}{rgb}{0.21,0.49,0.74}
\usepackage[pagebackref,breaklinks,colorlinks,allcolors=cvprblue]{hyperref}

\def\confName{CVPR}
\def\confYear{2027}

\title{Discovering 3D Symmetries via Geometric Consistency}
\author{
Nicolás Violante\textsuperscript{1} \quad
Thibault Groueix \quad
Thomas Leimkühler\textsuperscript{2} \quad
Vincent Lepetit\textsuperscript{1} \quad \\
\textsuperscript{1}LIGM, CNRS, Univ Gustave Eiffel, ENPC, Institut Polytechnique de Paris, France\\
\textsuperscript{2}Max-Planck-Institut für Informatik \& RWTH Aachen University, Germany\\
}

\begin{document}

\twocolumn[{\renewcommand\twocolumn[1][]{#1}\maketitle
\begin{center}
    \captionsetup{type=figure}
    \centering
    \includegraphics[width=\linewidth,  trim={0 0 0 30pt}, clip]{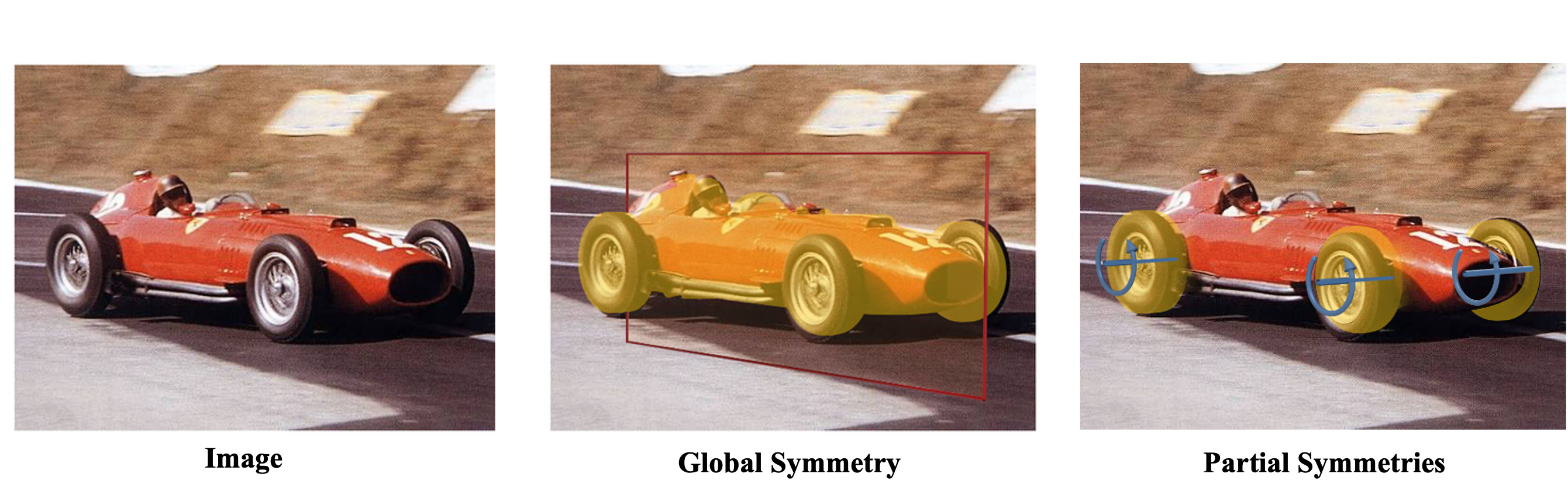}
    \vspace{-20pt}
    \captionof{figure}{
We propose the first method that predicts 3D symmetries from a single image. We detect both global symmetries (here a reflective symmetry) and partial symmetries (here three rotational symmetries). The regions of validity of the symmetries are shown in yellow.
}
    \label{fig:teaser}
\end{center}}]

\input{sec/0_abstract}

\input{sec/1_intro}
\input{sec/2_related_work}

\input{sec/3_defs}

\input{sec/4_method}

\input{sec/7_eval}

\input{sec/8_conclusions}

\section*{Acknowledgments}
This project was funded by the European Research Council (ERC) Advanced Grant EXPLORER (101097259). Views and opinions expressed are however those of the author(s) only and do not necessarily reflect those of the European Union or the European Research Council. Neither the European Union nor the granting authority can be held responsible for them.

\section*{LLM Usage Statement} 
We used OpenAI Codex Sol to assist in coding, experimentation, and manuscript preparation. We use Qwen3.6-27B~\cite{qwen36_27b} to provide a VLM analysis on top of the detections of our method.

{
    \small
    \bibliographystyle{ieeenat_fullname}
    \bibliography{cleaned_main}
}

\input{sec/X_suppl}

\end{document}

%% file: preamble.tex
\usepackage{colortbl}
\usepackage{booktabs}
\usepackage{subcaption}
\usepackage{makecell}
\usepackage{pifont}
\usepackage{amssymb}
\usepackage[normalem]{ulem}
\usepackage{tikz}

\newcommand{\cmark}{\ding{51}}
\newcommand{\xmark}{\ding{55}}
\definecolor{tabfirst}{rgb}{1, 0.7, 0.7}
\definecolor{tabsecond}{rgb}{1, 0.85, 0.7}
\definecolor{tabthird}{rgb}{1, 1, 0.7}

\usepackage{xcolor}

\input{vincents_commands}

\addeditor{vincent}{VL}{0.0, 0.5, 0.0}
\addeditor{nicolas}{NV}{0.0, 0.0, 0.9}

\newcommand{\pcd}{\mathcal{P}}

\newcommand{\R}{\mathbb{R}}

%% file: vincents_commands.tex
\usepackage{dsfont}
\usepackage{etoolbox}
\usepackage{color}

\newif\ifshowedits

\newcommand{\addeditor}[3]{\definecolor{#1color}{rgb}{#3}
  \expandafter\newcommand\csname #1\endcsname[1]{\ifshowedits
    {\color{#1color} ##1}\else
    {##1}\fi
  }\expandafter\newcommand\csname #1rmk\endcsname[1]{\ifshowedits
    {\color{#1color} {\bf [#2: ##1]}}
  \fi
  }\expandafter\newcommand\csname #1rpl\endcsname[2]{\ifshowedits
    {\color{#1color} ##1 \sout{##2}}
  \else
    {##1}
  \fi
  }}

\newcommand{\createtextvar}[1]{
  \expandafter\newcommand\csname #1\endcsname{{\text{#1}}
}}

\usepackage[bigfiles]{pdfbase}
\ExplSyntaxOn
\NewDocumentCommand\embedvideo{smm}{
  \group_begin:
  \leavevmode
  \tl_if_exist:cTF{file_\file_mdfive_hash:n{#3}}{
    \tl_set_eq:Nc\video{file_\file_mdfive_hash:n{#3}}
  }{
    \IfFileExists{#3}{}{\GenericError{}{File~`#3'~not~found}{}{}}
    \pbs_pdfobj:nnn{}{fstream}{{}{#3}}
    \pbs_pdfobj:nnn{}{dict}{
      /Type/Filespec/F~(#3)/UF~(#3)
      /EF~<</F~\pbs_pdflastobj:>>
    }
    \tl_set:Nx\video{\pbs_pdflastobj:}
    \tl_gset_eq:cN{file_\file_mdfive_hash:n{#3}}\video
  }
  \pbs_pdfobj:nnn{}{dict}{
    /Type/RichMediaInstance/Subtype/Video
    /Asset~\video
    /Params~<</FlashVars (
      source=#3&
      skin=SkinOverAllNoFullNoCaption.swf&
      skinAutoHide=true&
      skinBackgroundColor=0x5F5F5F&
      skinBackgroundAlpha=0.75
    )>>
  }
  \pbs_pdfobj:nnn{}{dict}{
    /Type/RichMediaConfiguration/Subtype/Video
    /Instances~[\pbs_pdflastobj:]
  }
  \pbs_pdfobj:nnn{}{dict}{
    /Type/RichMediaContent
    /Assets~<<
      /Names~[(#3)~\video]
    >>
    /Configurations~[\pbs_pdflastobj:]
  }
  \tl_set:Nx\rmcontent{\pbs_pdflastobj:}
  \pbs_pdfobj:nnn{}{dict}{
    /Activation~<<
      /Condition/\IfBooleanTF{#1}{PV}{XA}
      /Presentation~<</Style/Embedded>>
    >>
    /Deactivation~<</Condition/PI>>
  }
  \hbox_set:Nn\l_tmpa_box{#2}
  \tl_set:Nx\l_box_wd_tl{\dim_use:N\box_wd:N\l_tmpa_box}
  \tl_set:Nx\l_box_ht_tl{\dim_use:N\box_ht:N\l_tmpa_box}
  \tl_set:Nx\l_box_dp_tl{\dim_use:N\box_dp:N\l_tmpa_box}
  \pbs_pdfxform:nnnnn{1}{1}{}{}{\l_tmpa_box}
  \pbs_pdfannot:nnnn{\l_box_wd_tl}{\l_box_ht_tl}{\l_box_dp_tl}{
    /Subtype/RichMedia
    /BS~<</W~0/S/S>>
    /Contents~(embedded~video~file:#3)
    /NM~(rma:#3)
    /AP~<</N~\pbs_pdflastxform:>>
    /RichMediaSettings~\pbs_pdflastobj:
    /RichMediaContent~\rmcontent
  }
  \phantom{#2}
  \group_end:
}
\ExplSyntaxOff

\usepackage{graphicx}

\newcommand{\mycomment}[1]{}

\newcommand{\vcomment}[1]{}

%% file: sec/0_abstract.tex
\begin{abstract}
Symmetries are transformations that map a shape, or a subregion of it, into itself. We exploit this general geometric definition to detect reflective and rotational symmetries, global and partial, without any symmetry annotation. For partial symmetries, both the symmetry and its region of validity must be estimated. Our key observation is that, on a point cloud, both can be jointly represented and optimized using superquadric primitives that define the regions of validity and symmetry transformation. Together with an image-to-3D model we can detect 3D partial and global symmetries from a single image. We also use this definition as a unsupervised loss to train a feedforward detector of global 3D symmetries from single images, using synthetic renderings paired with complete point clouds for training. While this feedforward method does not require annotated symmetries for training, it outperforms existing supervised methods. Code and data will be made available.

\end{abstract}

%% file: sec/1_intro.tex
\section{Introduction}

Symmetry appears throughout nature and human-made objects and structures. When we digitize the real-world into scans or images, these symmetries become a valuable prior for many applications~\cite{mitraSymmetry3DGeometry2013}: completing occluded objects~\cite{zhangSingleDepthimage3D2023,thrunShapeSymmetry2005,sungDatadrivenStructuralPriors2015, maSymmetricShapePreservingAutoencoder2023}, removing redundant parts for compression~\cite{simariFoldingMeshesHierarchical2006, knodtTextureSizeReduction2025}, guiding image and shape generation~\cite{yaoFront2BackSingleView2020, liSymmetryStrikesBack2024, caytuiroSymmetryMattersAuditing2026, haraSphericalImageGeneration2021} and refinement~\cite{mitraSymmetrization2007}. It is also important to know object symmetries in advance in order to learn to predict their 6D poses properly~\cite{manhardt2019iccv, zhaoLearningSymmetryAwareGeometry2023, moES6DComputationEfficient2022} and inverse rendering~\cite{wuUnsupervisedLearningProbably2020}. Beyond single objects, repetitive structures can be jointly processed to improve reconstruction quality~\cite{wu2026jrm, ViolanteSplatAndReplace2025}.

However, on images, previous works have mostly focused on global reflective symmetries~\cite{zhouNeRDNeural3D2021,liSymmetryStrikesBack2024} and predict only plane orientation. Others detect rotational symmetries but require sensor depth~\cite{shiSymmetryNetLearningPredict2020}. Moreover, these methods rely on symmetries annotations for training. For partial symmetries on 3D shapes, voting methods~\cite{mitraPartialApproximateSymmetry2006, jeRobustSymmetryDetection2024} accumulate evidence for symmetries, but large symmetries tend to dominate and their region of validity are estimated afterwards.

In this paper, we propose an approach that provides both the global and partial symmetries of objects from images, and that considers both reflective and rotational symmetries, including the complete equations of planes and axes of symmetry. To do this, we directly exploit the geometrical definition of a symmetry. 
Our approach does not require any symmetry annotation. To the best of our knowledge, this is the first method to tackle 3D partial symmetry detection from a single image. It relies on test-time optimization over a point cloud retrieved from the input image using an image-to-3D model. We also apply the same principles to train the first unsupervised feedforward model for detecting global symmetries directly from an image without symmetry annotations, achieving state-of-the-art results compared to supervised baselines~\cite{zhouNeRDNeural3D2021,liSymmetryStrikesBack2024}.

To look for symmetries in a unsupervised way, we look for transformations under which a shape, or a subregion of it, is invariant. This can be done by measuring the distance between the original shape and its transformed counterpart. Moreover, if the shape is represented as a point cloud, the Chamfer distance provides a differentiable formulation that can be used for unsupervised training. We can thus retrieve the symmetry parameters by minimizing the distance between the point cloud and the transformation induced by the symmetry parameters. 

For \textit{partial} symmetry detection, the challenge is to jointly identify the symmetry transformation and its region of validity.
Previous works~\cite{mitraPartialApproximateSymmetry2006, jeRobustSymmetryDetection2024} accumulate evidence for candidate symmetries and grow their region of validity afterwards. This, however, favors symmetries that dominate the accumulation, and requires about 40 minutes per 3D shape in our experiments.

Our key idea to represent a partial symmetry is to introduce superquadric primitives~\cite{Superquadrics1981Barr}: the insides of the superquadrics give us potential regions of validity. Note that is is different from works that use primitives to approximate 3D shapes~\cite{fedeleSuperDec3DScene2025, ganeshanResidualPrimitiveFitting2025, wangLightSQStructureawareShape2025}: we do not expect the superquadrics to fit the object but to contain points that have a partial symmetry. Superquadrics are defined by only five shape parameters, plus six to position and orient them. The regions of validity become thus differentiable, and can be included in the optimization. In fact, since superquadrics have symmetries, we can make the symmetry parameters a function of the superquadrics parameters. The number of parameters for a partial symmetry is thus not significantly larger than for a global one (11 vs. 6). 
We also maximize the size of the regions of validity while keeping the symmetry error within a tolerance, which handles nested regions, as the larger regions are preferred if they are invariant under the same transformation. 

We evaluate our optimization approach on 50 manually annotated shapes, covering a range of objects with reflective and rotational symmetries, both global and partial.

In summary, our contributions are:
\begin{itemize}
    \item An optimizer that jointly detects partial symmetries and their regions of validity on point clouds using superquadrics. Paired with an image-to-3D model, we can retrieve partial 3D symmetry  from a single image.
    \item A feedforward model to detect global 3D symmetries from single images. We train it in a unsupervised way on images paired with point clouds to compute the loss, requiring no symmetry ground-truth annotations.
    \item A dataset of 50 shapes annotated with partial symmetries.
\end{itemize}

In the remainder of this paper, after discussing related work, we first formalize global and partial symmetries. From these definitions, we introduce the losses we use in both our feedforward model and our optimizer. We then describe our feedforward model that predicts global symmetries from single images, and our optimizer that predicts partial symmetries from point clouds, and how we use it with an image-to-3D model to recover partial symmetries from images.

%% file: sec/2_related_work.tex
\section{Related Work}

We review symmetry detection on 3D shapes and images, and shape understanding with primitives.

\paragraph{Symmetry Detection on 3D Shapes.} Voting-based methods~\cite{mitraPartialApproximateSymmetry2006, jeRobustSymmetryDetection2024,paulyDiscoveringStructuralRegularity2008} detect symmetries in 3D shapes by randomly sampling pairs of surface points and accumulating evidence for candidate planes in parameter space and then clustering. This approach can detect partial symmetries, but tends to favor large dominant symmetries, and their regions of validity need to be determined afterwards.
Unlike these works,
Ecins et al.~\cite{ecinsDetectingReflectionalSymmetries2017} refine initial candidate planes and dense correspondences to detect global reflections. 
In contrast, our optimizer jointly estimates symmetry transformations and their regions of validity using superquadric primitives~\cite{Superquadrics1981Barr}, 
allowing us to detect both large and small partial symmetries.

PRS-Net~\cite{gaoPRSNetPlanarReflective2021}, a learning-based method on voxel grids of 3D shapes, is trained without symmetry annotations by symmetrizing a point cloud extracted from the shape and minimizing its distance to the original. We use this geometric consistency as part of our optimization objective but, different from PRS-Net, which only detects global symmetries, we detect partial symmetries using superquadrics to find the symmetry transformations and their regions of validity. We also train our feedforward model to predict global symmetries directly from images, which unlike voxel grids, only observe a part of the object.

\paragraph{Symmetry Detection on Images.}
SymmetryNet~\cite{shiSymmetryNetLearningPredict2020} predicts reflective and rotational symmetries from an RGB-D image, trained on ground-truth symmetries. A separate model is needed for each dataset due to the depth distribution shift in the RGB-D images. In contrast, our feedforward model for global symmetry detection does not require symmetry annotations for training or sensor depth.

NeRD~\cite{zhouNeRDNeural3D2021} inputs an RGB image and detects a plane of symmetry in a coarse-to-fine manner by minimizing a cost volume. Reflect3D~\cite{liSymmetryStrikesBack2024} defines a fixed set of hypotheses that are refined via a cross-attention module conditioned on image features~\cite{oquab2023dinov2}. Both use supervised training with ground-truth reflective symmetries, and due to the scale ambiguity of single images, predict only the direction of the reflection planes. 
Our feedforward global symmetry detector instead uses rendered images paired with complete point clouds to evaluate geometric consistency for training, allowing it to learn both reflective and rotational symmetries without requiring supervision.  We are also able to predict the full 3D parameters of the planes and axes of symmetry: To do so, we predict a pointmap from the image~\cite{wangVGGT2026}, normalize it, and jointly encode with the image, which gives the predictions a 3D frame and a reference scale. During training, the predictions are transformed from the pointmap frame to the point cloud frame to compute the loss.

Other recent methods 
rely on complex labeling pipelines based on COLMAP~\cite{COLMAP2016} reconstructions of landmark buildings, focusing on facades~\cite{chenArchSymDetecting3DGrounded2026}.

Partial symmetry detection from images requires not only estimating symmetry transformations, as in the global case, but also identifying their regions of validity, which may include unseen surfaces. To our knowledge, no prior work addresses this. For this, we propose a two-stage approach. We exploit the strong shape priors learned by recent image-to-3D methods from large-scale datasets~\cite{xiangNativeCompactStructured2025,jia2025ultrashape,xiang2025structured,hunyuan3d2025hunyuan3d} to reconstruct complete geometry from the input image. Then we use our optimization-based method to jointly estimate symmetry transformations and their regions of validity. Core to our formulation is the use of superquadric~\cite{Superquadrics1981Barr}  primitives to represent the partial symmetries.

\paragraph{Primitive-based Shape Understanding.} Parametric primitives represent different shapes with a trade-off between expressiveness and compactness, and can decompose them into individual non-overlapping parts~\cite{fedeleSuperDec3DScene2025, ganeshanResidualPrimitiveFitting2025, wangLightSQStructureawareShape2025}. 
Our goal is to identify regions of validity of partial symmetries, which can overlap and need not cover the full shape. We use superquadrics~\cite{Superquadrics1981Barr} to parameterize both candidate symmetry transformations and their regions of validity with a compact representation.

%% file: sec/3_defs.tex
\section{Symmetry and Geometric Consistency}

We introduce formal definitions of symmetries and related losses that will be useful to describe our method in the next sections.

\subsection{Definitions}
A symmetry can be formalized as a geometric transformation $T$ or a (possibly infinite) set of geometric transformations $T$ under which a shape $\mathcal{S}$ is invariant: $T(\mathcal{S}) = \mathcal{S}$. A symmetry is global if it preserves the entire object, and partial if it preserves only a subregion. In our experiments, we consider two common types of symmetry: reflective symmetries and rotational symmetries.

\textbf{Reflective symmetries.} We parameterize the plane of symmetry by a unit normal $\mathbf{n} \in \mathbb{R}^3$ and an offset $d \in \mathbb{R}$.
The reflection across the plane is the transformation $\Pi:\R^3 \rightarrow \R^3: \Pi(\mathbf{x}) = \mathbf{x} - 2\,(\mathbf{n}^\top \mathbf{x} + d)\,\mathbf{n} \>$.

\textbf{Rotational symmetries.} We parameterize the axis of symmetry by a unit direction $\mathbf{u} \in \R^3$ and a point $\mathbf{c}\in \R^3$.
We denote the rotation by an angle $\phi$ about the axis by $R_{\phi}:\R^3 \rightarrow \R^3:
R_\phi(\mathbf{x}) = \mathbf{c} + A(\mathbf{u},\phi)(\mathbf{x}-\mathbf{c}) \>$,
where $A(\mathbf{u},\phi)$ is the rotation matrix about $\mathbf{u}$ by angle $\phi$.

Rotational symmetries can be discrete or continuous. Discrete rotational symmetries form a cyclic group $C_n$ of order $n$, where angles $2\pi k/n$ for $k=0,\dots,n-1$ preserve the symmetry. On the other hand, continuous rotations, denoted $C_{\infty}$, preserve the symmetry under any angle.

\subsection{Geometric Consistency and Losses}
\label{sec:geometric_consistency}

In practice, objects can be represented as meshes, SDFs, point clouds, etc. In the case of point clouds, the definition of symmetry can be turned into a differentiable loss that measures geometric consistency under geometric transformation.
Given a point cloud $\pcd=\{\mathbf{p}_i\}_{i=1}^N$, we measure the geometric consistency of a candidate transformation $T$ with a weighted Chamfer distance $d(T(\pcd),\pcd)$, where weight $\omega_i$ specifies if point $\mathbf{p}_i \in \R^3$ belongs to the region of validity or not. In principle, $\omega_i \in \{0,1\}$ but for training and optimization purposes, we relax them to be in $[0,1]$ based on the distance to a superquadric's surface (Sec.~\ref{sec:partial_symmetry_pointclouds}):
\begin{equation}
    d(\mathcal{A},\mathcal{B})
    =
    \frac{
        \sum_{\mathbf{p}_i\in\mathcal{A}} \omega_i
        \min_{\mathbf{p}_j\in\mathcal{B}}
        \|\mathbf{p}_i-\mathbf{p}_j\|^2
    }{
        \sum_{\mathbf{p}_i\in\mathcal{A}} \omega_i
    }.
\end{equation}

\vincentrmk{i dont understand this equation and its relation with $\omega_i$. we can remove it from here as this will be explained in section 5}

Both our feedforward model for global symmetries (Sec.~\ref{sec:global_symmetry_images}) and our optimizer for partial symmetries (Sec.~\ref{sec:partial_symmetry_pointclouds}) use the same underlying geometric formulation. For global symmetries, all weights are $\omega_i=1$, recovering the usual Chamfer distance; for partial symmetries, weights are given by primitive memberships.

\textbf{Reflective symmetry loss.} A reflective symmetry splits the  point cloud $\pcd$ into two halves, $\pcd_q^{+}$ and $\pcd_q^{-}$. We sum the distances from each reflected half to the opposite half:
\begin{equation}
    \mathcal{L}_q =
    d\left(\Pi_q(\pcd_q^{+}),\pcd_q^{-}\right)
    +d\left(\Pi_q(\pcd_q^{-}),\pcd_q^{+}\right) \> .
\end{equation}

\textbf{Rotational symmetry loss.} To evaluate a rotational symmetry, we sample angles $\phi$, and rotate $\pcd$ about the predicted axis to compute the Chamfer distance:
\begin{equation}
     \mathcal{L}_q= \mathbb{E}_{\phi} [d\left(R_{q,\phi}(\pcd),\pcd\right) ] \> .
\end{equation}

\vincent{
We sample one random angle per iteration. This formulation considers all rotational symmetries. Further analysis on the detection enables classifying them as either continuous or discrete (see Sec.~\ref{supp:hierarchy} - Fig.\ref{fig:discrete-rotation-analysis}).}

%% file: sec/4_method.tex
\section{Global Symmetry from an Image}
\label{sec:global_symmetry_images}

\input{sec/figures/global_symmetry_overview/global_symmetry_overview}

We train a feedforward model to predict global symmetries from a single image using geometric consistency losses~(Sec.~\ref{sec:geometric_consistency}) with all point weights $\omega_i$ set to 1. 
We train separate models for reflective and rotational symmetries.

\subsection{Symmetry Prediction}
Our model takes a single image $I$ and outputs $Q$ global symmetry predictions together with their confidence scores. 
\vincentrmk{you show only examples of objects with only 1 global symmetry. It is confusing to say here you predict multiple symmetries.  You should have examples early in the paper or in this section of objects with more than 1 global symmetry}

We extract image features~\cite{oquab2023dinov2} with a pretrained encoder $\mathcal{E}_{\mathrm{img}}$ and geometry features with a trainable ViT encoder $\mathcal{E}_{\mathrm{geo}}$~\cite{dosovitskiyImageWorth16x162021} on a normalized pointmap $P(I)$ predicted with VGGT-$\Omega$~\cite{wangVGGT2026}. The pointmap provides a 3D frame for the predictions and a reference scale. We concatenate both features as input to a trainable Transformer~\cite{vaswani2017attention} decoder $\mathcal{D}$:
\begin{equation}
    F=\operatorname{Concat}\left(
    \mathcal{E}_{\mathrm{img}}(I),
    \mathcal{E}_{\mathrm{geo}}(P(I))
    \right) \> .
\end{equation}

We initialize query directions $\{\mathbf{a}_q\}_{q=1}^{Q}$ with fixed anchors distributed over a hemisphere~\cite{liSymmetryStrikesBack2024} in the pointmap frame. These cover a range of initial directions, which the model learns to \textit{refine} through corrections $\{\mathbf{c}_q\}_{q=1}^{Q}$. Each anchor direction is encoded with Fourier features $\gamma(\cdot)$ and passed through an MLP to obtain a query embedding $\mathbf{z}_q=\operatorname{MLP}(\gamma(\mathbf{a}_q))$. The queries attend to the image and pointmap features through the decoder $\mathcal{D}$. A prediction head  estimates a rotation correction $\mathbf{r}_q$, which is applied to the anchor direction, and a confidence score $s_q$:
\begin{align}
    (\mathbf{r}_q,s_q)
    &= \operatorname{Head}\!\left(\mathcal{D}(\mathbf{z}_q,F)\right),
    \qquad q=1,\ldots,Q
\end{align}
The corrected direction is then interpreted as the reflection plane normal or rotation axis direction.

To locate the planes and axes in 3D, we predict candidate positions from the pointmap features. An MLP predicts a 3D displacement for each patch, which we add to its average point position to obtain a vote $\mathbf{v}_i$. Each query then selects where to place its offset through a separate attention layer over these votes, giving $\mathbf{c}_q=\sum_i\alpha_{qi}\mathbf{v}_i$. For reflections, this point determines the plane offset $d_q=-\mathbf{n}_q^\top\mathbf{c}_q$; for rotations, it lies on the predicted axis.

\textbf{Encoders.} 
We obtain camera-space pointmaps with VGGT-$\Omega$~\cite{wangVGGT2026}. For training, we align the predicted pointmap to rendered depth using Umeyama's method, which aligns the pointmap and the complete point cloud used for the loss. The pointmap is then normalized inside the unit sphere. 

We apply dropout on the DINOv2~\cite{oquab2023dinov2} features with a probability of $40\%$, which prevents the model from relying only on them and ignoring the pointmap features.

\noindent \textbf{Training data.} We train on objects from Objaverse++~\cite{lin2025objaverse++} with LVIS categories~\cite{gupta2019lvis}. In total, we train on $96$K renderings of $6$K objects, about $10\times$ less data than Reflect3D~\cite{liSymmetryStrikesBack2024}, which is trained with annotated symmetries on 1M renderings of 85K objects from LVIS and ShapeNet~\cite{chang2015shapenet}.

\subsection{Training Details}
We follow the geometric consistency formulation for global reflective and rotational symmetry losses (Sec.~\ref{sec:geometric_consistency}).

\textbf{Aggregation.} We obtain several candidate symmetries whose losses must be aggregated into one. 
Our experiments show that a simple average is problematic for learning, because directly averaging the losses $\mathcal{L}_q$ gives too much influence to poorly fitting queries. Instead, we aggregate them with a softmin operation to give more weight to the best-fitting queries:
\begin{equation}\label{eq:aggregation}
    \mathcal{L}_{\mathrm{sym}}
    =-\tau\log\left(
      \frac{1}{Q}\sum_{q=1}^{Q}
      \exp\left(-\frac{\mathcal{L}_q}{\tau}\right)
    \right) \> .
\end{equation}

\noindent \textbf{Anchor Regularization.} To prevent predicted directions from collapsing early in training, we regularize their rotation corrections toward the identity:
\begin{equation}
    \mathcal{L}_{\mathrm{anchor}}
    =\frac{\sum_q (1-\rho_q)\,\|A_q-I\|_F^2}
           {\sum_q (1-\rho_q)} \> ,
\end{equation}
where the gate $\rho_q=\operatorname{sg}(\operatorname{softmax}_q(-\mathcal{L}_q/\tau))$ leaves the best-fitting queries less constrained; $\operatorname{sg}(\cdot)$ is the stop-gradient operator. We anneal the regularization weight to zero so predictions can move away from their anchors as training progresses.

\noindent \textbf{Confidence Prediction.} We jointly train a confidence score per query using the target $\hat{s}_q=\operatorname{sg}(\operatorname{sigmoid}((r_0-\mathcal{L}_q/h^2)/w))$, which assigns higher confidence to lower errors. Here, $h$ is the point cloud's median nearest-neighbor distance, and $r_0=32$ and $w=4$ are set empirically. We train the predicted scores with a MSE loss $\mathcal{L}_{\mathrm{conf}}$.

\noindent \textbf{Offset Regularization.} We additionally regularize plane offsets in world coordinates $d_{q,\mathrm{world}}$ with: 
\begin{equation}
\mathcal{L}_{\mathrm{offset}}=\frac{1}{Q}\sum_q d_{q,\mathrm{world}}^2 \> . 
\end{equation}

Our complete training objective is:
\begin{equation}
    \mathcal{L}
    ={}\mathcal{L}_{\mathrm{sym}}
    +\lambda_{\mathrm{anchor}}\mathcal{L}_{\mathrm{anchor}}
    +\lambda_{\mathrm{conf}}\mathcal{L}_{\mathrm{conf}}
    +\lambda_{\mathrm{offset}}\mathcal{L}_{\mathrm{offset}} \> .
\end{equation}

We train the pointmap encoder and the decoder jointly. We use a batch size of $128$, and optimize using Adam~\cite{kingma2014adam} for 20K steps. We use a learning rate of $1\times10^{-4}$ and follow a decaying cosine schedule with 1K steps of linear warm-up. We set $\lambda_{\mathrm{conf}}=0.1$ and $\lambda_{\mathrm{offset}}=0.1$, the anchor weight $\lambda_{\mathrm{anchor}}$ follows a cosine decay from one to zero. Training takes about 1h15min on 4 NVIDIA H100 GPUs.

\section{Partial Symmetry from a Point Cloud}
\label{sec:partial_symmetry_pointclouds}

We now turn to partial symmetry detection, where we estimate both the transformations and their regions of validity using geometric consistency (Sec.~\ref{sec:geometric_consistency}). 

\vincentrmk{maybe add a figure? this should be discuss in the introduction and only in the introduction with just a reminder here}

We represent the transformation and the region of validity using superquadric primitives~\cite{Superquadrics1981Barr}. We jointly optimize their position, orientation and shape parameters. Using many primitives let us find different symmetries, which may overlap. We maximize the size of each region of validity while keeping the symmetry error of its corresponding transformation within a tolerance.

\subsection{Superquadrics}
\label{sec:superquadrics}

 To detect partial symmetries on a point cloud $\pcd$, we propose a primitive-based approach using superquadrics~\cite{Superquadrics1981Barr}, a family of primitives with planes of reflective symmetry and axis of rotational symmetry. An axis-aligned superquadric is defined by its shape parameters $\varepsilon_1, \varepsilon_2 \in [0, 2)$ and scale parameters $s_x, s_y, s_z \in [0, +\infty )$, with its surface given implicitly by $f(x,y,z)=1$, where
\begin{equation}
    f(x,y,z) =\left[\left(\frac{x}{s_x}\right)^{\frac{2}{\varepsilon_2}} + \left(\frac{y}{s_y}\right)^{\frac{2}{\varepsilon_2}}\right]^{\frac{\varepsilon_2}{\varepsilon_1}} + \left(\frac{z}{s_z}\right)^{\frac{2}{\varepsilon_1}} \> .
\label{eq:superquadric_implicit}
\end{equation}

Each primitive's local axes define three candidate planes or rotation axes through its center. We use separate sets of primitives for reflections and rotations. 

\subsection{Optimization Details}

\textbf{Region of validity.} We define the region of validity using point membership weights. For point $\mathbf{p}_i$ the weight for primitive $g$ is:
\begin{equation}
    \omega_{ig}
    =\operatorname{sigmoid}\left(
        \frac{1-f_g(\mathbf{p}_i)^{\varepsilon_{1g}/2}}
             {\tau_{\mathrm{region}}}
    \right) \> ,
\end{equation}
where $\tau_{\mathrm{region}}=0.1$ controls the membership boundary. 

The size of the region $S_g$ is the mean of the membership weights:
\begin{equation}
    S_g=\frac{1}{N}\sum_{i=1}^N\omega_{ig} \>.
\end{equation}

\noindent \textbf{Optimization Objective.} For each primitive $g$, we maximize its region size $S_g$ while penalizing symmetry errors above a tolerance $\tau_{\mathrm{eff}}$:
\begin{equation}
    \mathcal{L}_{gk}
    =-S_g+\lambda\max\left(
        \frac{\mathcal{L}_{sym}^{gk}}{\tau_{\mathrm{eff}}}-1,\,0
    \right) \> ,
\end{equation}
where $\mathcal{L}_{sym}^{gk}$ is the geometric consistency error of candidate $k$ of the primitive (Sec.~\ref{sec:geometric_consistency}), evaluated using
memberships weights $\omega_{ig}$. The first term encourages the region to grow, the second penalizes violations over the symmetry error tolerance. We set $\tau_{\mathrm{eff}}=0.5h^2$, where $h$ is the median nearest-neighbor distance between distinct points.

We aggregate the three candidate of each primitive (Eq.~\ref{eq:aggregation}) and keep the lowest-error candidate of each primitive after optimization.

We optimize all parameters with Adam~\cite{kingma2014adam} for 15K iterations at learning rate $0.001$, with a $5\%$ linear warm-up. Weight $\lambda$ increases from zero to one over the first $20\%$ of iterations with a cosine ramp. Sec.~\ref{supp:optimization_pcd} provides details on initialization and pruning.

\subsection{Hierarchical Symmetric Decomposition}

The raw output of our method is a set of partial reflective and rotational symmetries, which may be redundant.
We therefore propose to decompose them into a compact set of generators from which all symmetries can be recovered. To do so, we first merge duplicate detections, and then organize the result into a hierarchy based on the overlap of their supports. After this, we can propagate each parent’s transformations to its children to recover their counterparts. Moreover, these counterparts allows us to detect symmetries that the direction optimization might have missed~(Sec.~\ref{supp:hierarchy}).

\section{Partial Symmetries from an Image}
We experimented with a feedforward model for partial symmetry detection with superquadrics, but despite initial overfitting results on few objects, we observed early collapse when scaling to hundreds of objects. We believe this is due to the challenge of initializing and correcting superquadric anchors across different objects.

Therefore, leveraging our method to detect partial symmetry from point clouds, we propose a two-stage method to detect partial symmetries from single RGB images. First, we use an image-to-3D model, TRELLIS.2~\cite{xiangNativeCompactStructured2025}, to predict a complete 3D model from the input image. By training on large scale datasets of paired images and 3D models, these have a powerful 3D prior. Second, we apply our optimization method on the resulting point cloud.
We show examples on real images in Figs.~\ref{fig:teaser} and~\ref{fig:partial_real}, which include complex objects with several symmetries.

%% file: sec/figures/global_symmetry_overview/global_symmetry_overview.tex
\begin{figure*}
    \centering
    \includegraphics[width=\linewidth]{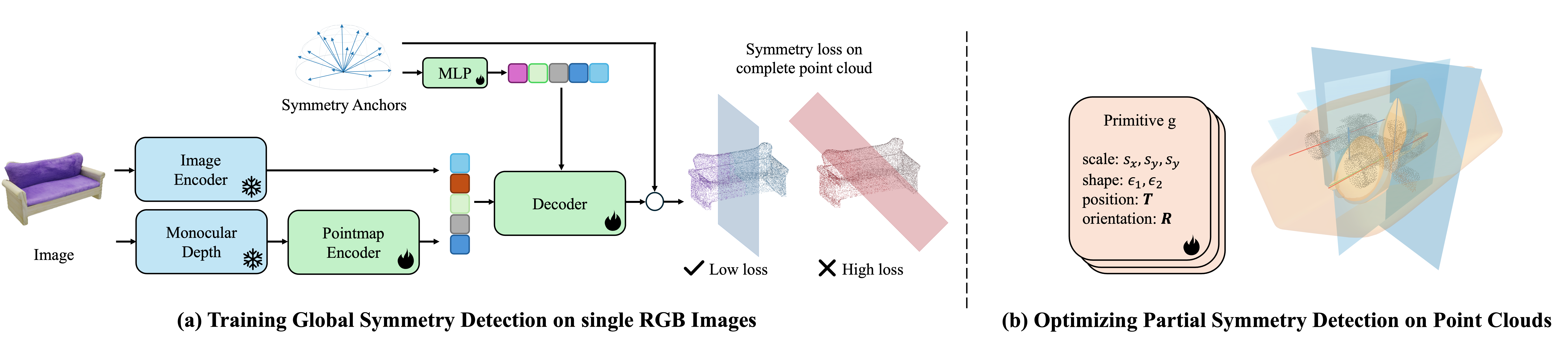}
    \caption{
    \textbf{Left:} Our feedforward model predicts global symmetries from a single RGB image and is made of: a decoder combining frozen image features, trainable pointmap features, and anchored symmetry queries to predict symmetry transformations and confidence scores. During training, the symmetry loss is computed on paired complete point clouds, without requiring any ground truth symmetry annotations. \textbf{Right:} To retrieve partial symmetries on point clouds, we jointly optimize the scale, shape, position, and orientation of several superquadric primitives to identify symmetry transformations (reflections and rotations) and their regions of validity.
    }
    \label{fig:placeholder}
\end{figure*}

%% file: sec/7_eval.tex
\section{Evaluation}

\paragraph{Metrics.} Following Reflect3D~\cite{liSymmetryStrikesBack2024}, we report F-scores at angular thresholds of $5^\circ$ and $15^\circ$, and average geodesic distance (GD). F@$\phi$ is the harmonic mean of precision and recall, considering a prediction correct when its angular error is below $\phi$. GD averages angular errors from predictions to ground truth and from ground truth to predictions. For partial symmetries from a point cloud, we first match predictions and annotations by region overlap.

\subsection{Global Symmetries from an Image}

\input{sec/figures/main_fig/figure}

\input{sec/tables/comaprison_table1_reflection}

\begin{figure}
    \centering
    \includegraphics[width=\linewidth]{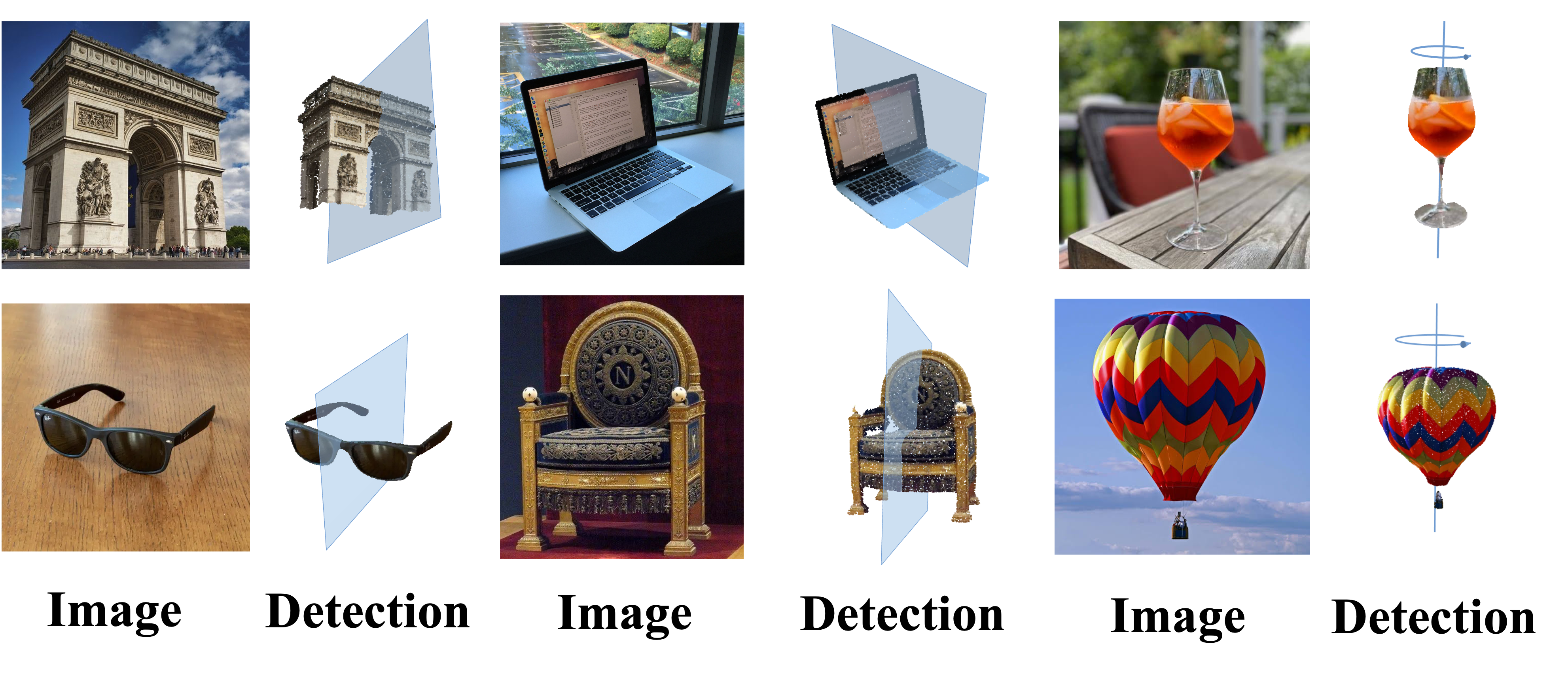}
    \caption{\textbf{Global Symmetry on Real Images}. We show predictions of our method on real images. We show the plane with highest confidence.}
    \label{fig:global_real}
\end{figure}

We compare our global symmetry detector against NeRD~\cite{zhouNeRDNeural3D2021}, Reflect3D~\cite{liSymmetryStrikesBack2024}, and SymmetryNet~\cite{shiSymmetryNetLearningPredict2020} in Table~\ref{tab:benchmark}. 
We evaluate on the GSO and OmniObject benchmarks of synthetic images following Reflect3D's protocol, and on the YCB benchmark from SymmetryNet, which includes real images and rotation annotations.

Our method, which is the only one trained without ground-truth symmetry annotations, achieves the highest reflection F@5 and F@15 on all three datasets. For rotations on YCB, we improve F@15 and GD over SymmetryNet, while obtaining a lower F@5, despite SymmetryNet being trained on in-distribution YCB data.

We also show qualitative results on real images in Fig.~\ref{fig:global_real}.

\subsubsection{Ablations}

\input{sec/tables/ablations_table3}

We ablate our design choices on GSO and OmniObject in Table~\ref{tab:ablations}.

\newcommand{\mypar}[1]{\noindent\textbf{#1}}

\mypar{DINO features.} We show the benefits of including pretrained DINO image features~\cite{oquab2023dinov2}. Also, our model performs better when using dropout for those image features, which prevents ignoring the pointmap features altogether, since they need to be learned from scratch.

\mypar{Query aggregation.} Using an average instead of softmin drastically reduces performance.

\mypar{Rotation anchor loss.} This loss encourages predicted directions to remain close to their initial values, preventing a collapse of all planes towards the same plane. 

\mypar{Pointmap normalization.} Directly using the pointmaps with the arbitrary scales predicted by VGGT-$\Omega$~\cite{wangVGGT2026} hurts performance.

\mypar{Data scaling.} We try varying size subsets of our training dataset ($2$K, $4$K and $6$K objects respectively), showing that performance tends to improve when scaling up the data.

\subsection{Partial Symmetry on a Point Cloud}

\input{sec/figures/comparison_pointcloud/comparison_pointcloud}

\input{sec/tables/comaprison_pcd_ours_langevin}

\begin{figure}
    \centering
    \includegraphics[width=0.95\linewidth]{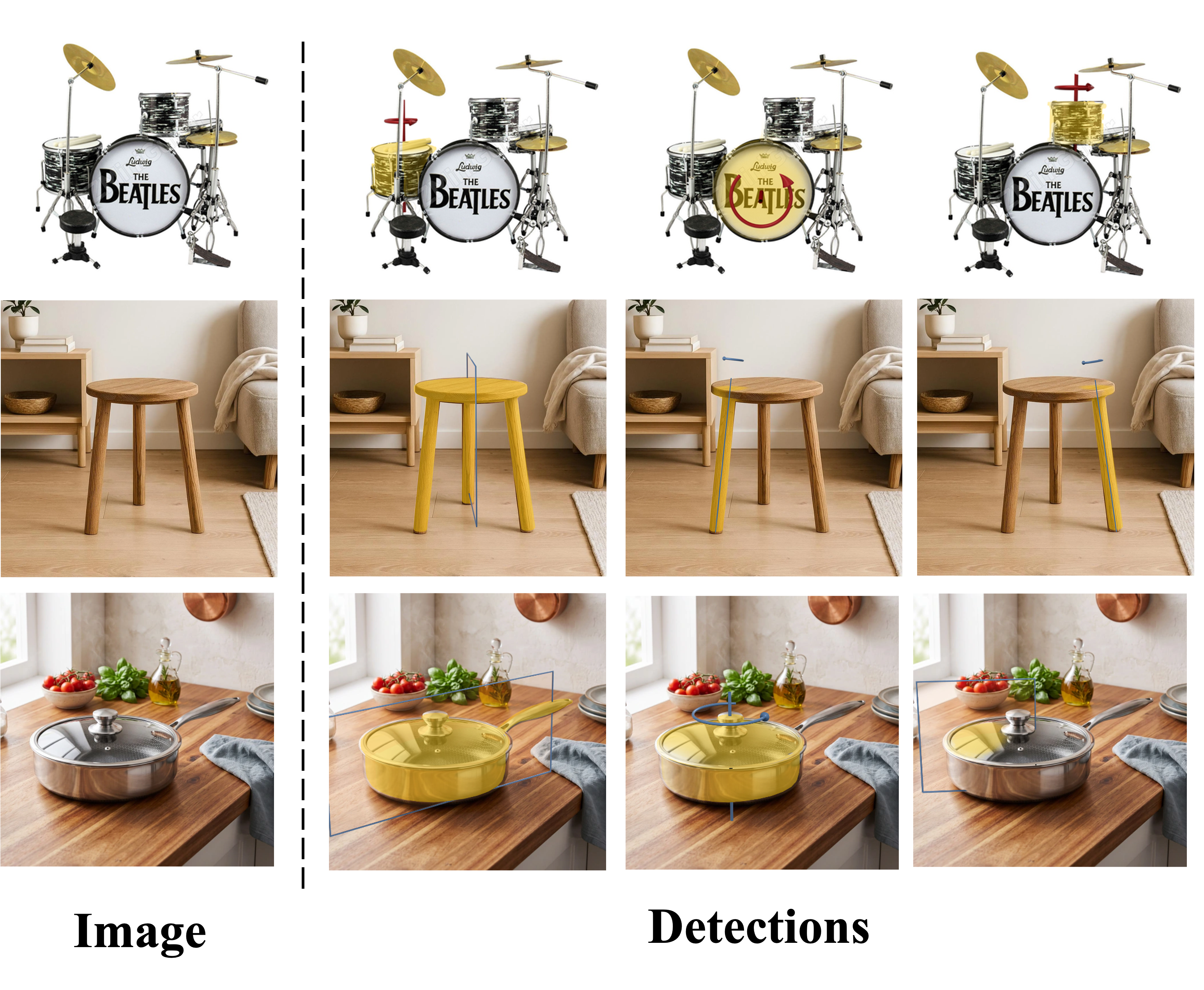}
    \vspace{-3mm}
    \caption{\textbf{Partial Symmetry on Real Images}. We show predictions of our method on real images.}
    \label{fig:partial_real}
\end{figure}

We compare our partial symmetry detector against Je at al.~\cite{jeRobustSymmetryDetection2024}, which detects reflective symmetries in a point cloud using a voting strategy. Since the released code does not provide regions of validity, we estimate them using region growing~(Sec.~\ref{supp:eval_pcd}).
For evaluation, we manually annotate 50 shapes with ground-truth partial symmetries from our global symmetry training data.
Results and ablations are shown in Table~\ref{tab:partial-symmetry-annotated}.  Our method is $4\times$ faster, improves over Je et al., and also detects rotational symmetries. The weight $\lambda$ ramp and the choice of $\tau_{\text{region}}$ improve performance.

\mypar{Hierarchical representation.} We evaluate the compactness of our hierarchy on our annotated 50 shapes in Table~\ref{tab:hierarchy}, after filtering, merging duplicates, and inferring rotations.

\input{sec/tables/compactness_recovery}

\mypar{Semantic filtering with VLMs.}
\label{sec:semantinc_filtering_vlms}
Our method detects partial symmetries using purely geometric criteria. 
In this experiment, we investigate whether a VLM (Qwen3.6-27B~\cite{qwen36_27b}) can provide an optional semantic judgment. Given four views of the point cloud and the detected symmetry, the VLM is instructed to discard detections that do not form coherent parts or subparts (Sec.~\ref{supp:eval_pcd}). We evaluate its keep/discard decisions in Table~\ref{tab:hierarchy}, where the VLM achieves a mean F1 score of $73.19\%$.

%% file: sec/figures/main_fig/figure.tex
\begin{figure*}[t]
  \centering
  \begingroup
  \setlength{\tabcolsep}{0pt}
  \renewcommand{\arraystretch}{1}
  \resizebox{0.95\linewidth}{!}{\begin{tabular}{@{}r@{\hspace{0.008\textwidth}}c@{\hspace{0.003\textwidth}}c@{\hspace{0.003\textwidth}}c@{\hspace{0.003\textwidth}}c@{\hspace{0.003\textwidth}}c@{\hspace{0.003\textwidth}}c@{\hspace{0.003\textwidth}}c@{\hspace{0.003\textwidth}}c@{}}
      \makebox[0.075\textwidth][c]{\raisebox{-0.5\height}{\rotatebox{90}{ \textbf{Image}}}} &
      \raisebox{-0.5\height}{\includegraphics[width=0.1368707\textwidth]{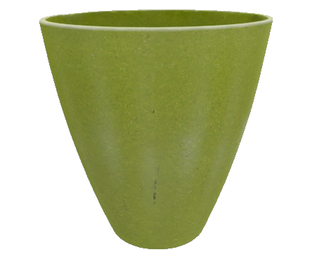}} &
      \raisebox{-0.5\height}{\includegraphics[width=0.1031996\textwidth]{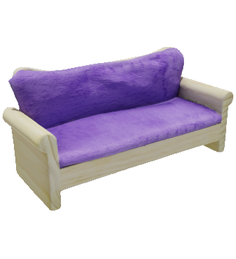}} &
      \raisebox{-0.5\height}{\includegraphics[width=0.0918302\textwidth]{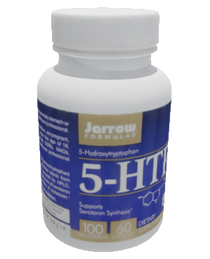}} &
      \raisebox{-0.5\height}{\includegraphics[width=0.1053860\textwidth]{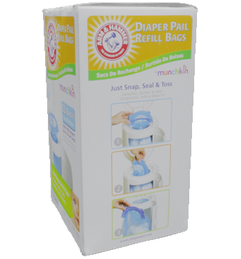}} &
      \raisebox{-0.5\height}{\includegraphics[width=0.1119453\textwidth]{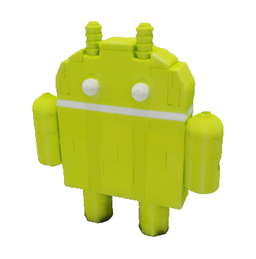}} &
      \raisebox{-0.5\height}{\includegraphics[width=0.1158809\textwidth]{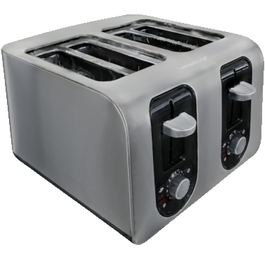}} &
      \raisebox{-0.5\height}{\includegraphics[width=0.1176301\textwidth]{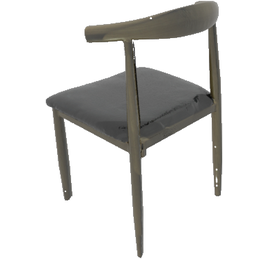}} &
      \raisebox{-0.5\height}{\includegraphics[width=0.1132572\textwidth]{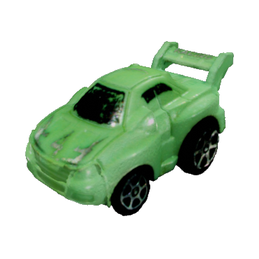}} \\[2pt]
      \makebox[0.075\textwidth][c]{\raisebox{-0.5\height}{\rotatebox{90}{ \textbf{Ours}}}} &
      \raisebox{-0.5\height}{\includegraphics[width=0.1368707\textwidth]{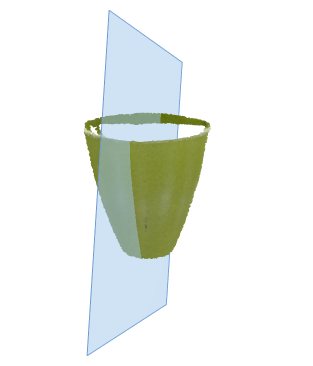}} &
      \raisebox{-0.5\height}{\includegraphics[width=0.1031996\textwidth]{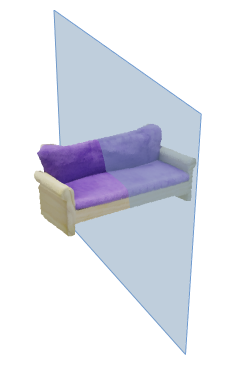}} &
      \raisebox{-0.5\height}{\includegraphics[width=0.0918302\textwidth]{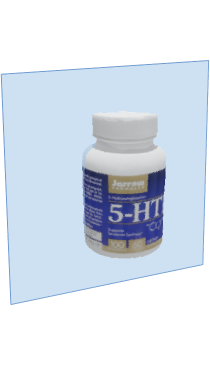}} &
      \raisebox{-0.5\height}{\includegraphics[width=0.1053860\textwidth]{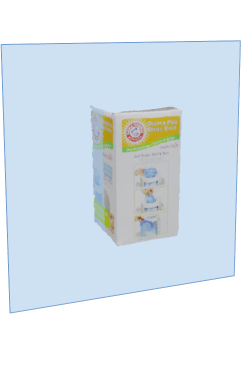}} &
      \raisebox{-0.5\height}{\includegraphics[width=0.1119453\textwidth]{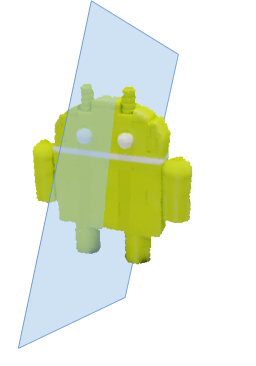}} &
      \raisebox{-0.5\height}{\includegraphics[width=0.1158809\textwidth]{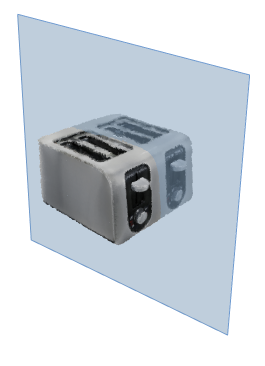}} &
      \raisebox{-0.5\height}{\includegraphics[width=0.1176301\textwidth]{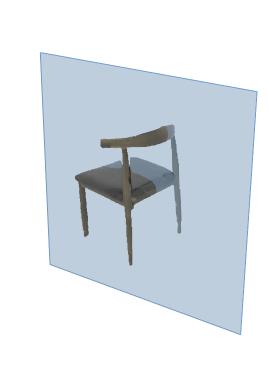}} &
      \raisebox{-0.5\height}{\includegraphics[width=0.1132572\textwidth]{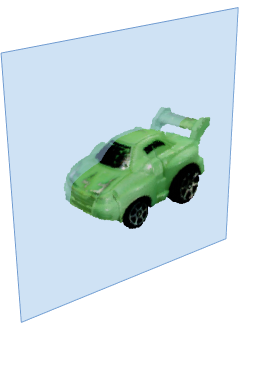}} \\[2pt]
      \makebox[0.075\textwidth][c]{\raisebox{-0.5\height}{\rotatebox{90}{\textbf{Reflect3D}}}} &
      \raisebox{-0.5\height}{\includegraphics[width=0.1368707\textwidth]{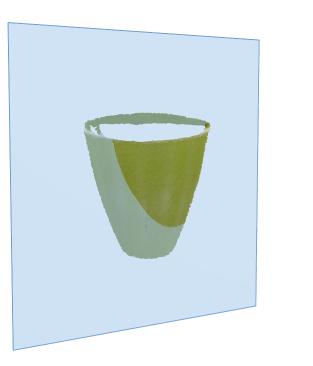}} &
      \raisebox{-0.5\height}{\includegraphics[width=0.1031996\textwidth]{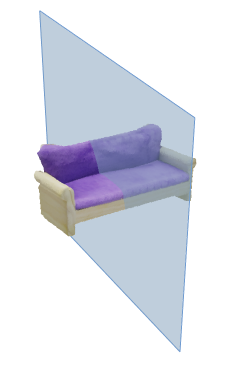}} &
      \raisebox{-0.5\height}{\includegraphics[width=0.0918302\textwidth]{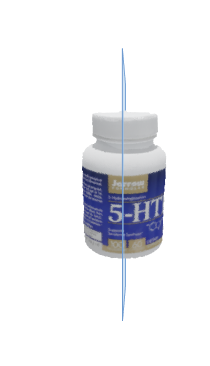}} &
      \raisebox{-0.5\height}{\includegraphics[width=0.1053860\textwidth]{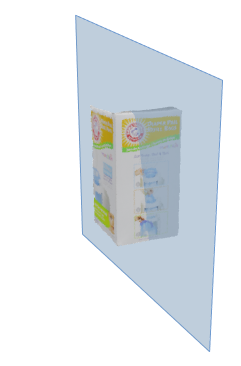}} &
      \raisebox{-0.5\height}{\includegraphics[width=0.1119453\textwidth]{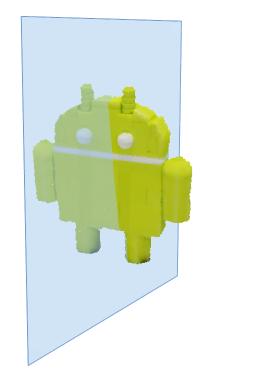}} &
      \raisebox{-0.5\height}{\includegraphics[width=0.1158809\textwidth]{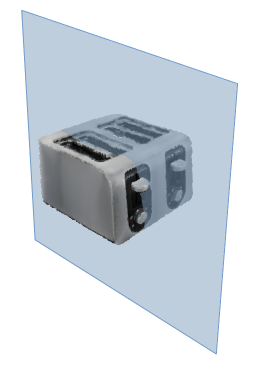}} &
      \raisebox{-0.5\height}{\includegraphics[width=0.1176301\textwidth]{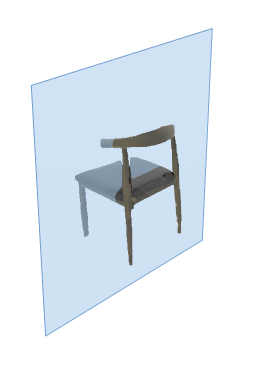}} &
      \raisebox{-0.5\height}{\includegraphics[width=0.1132572\textwidth]{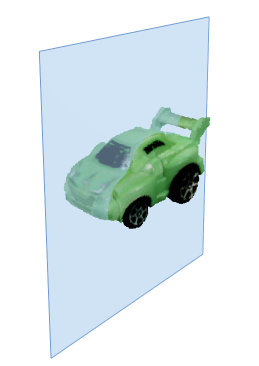}} \\[2pt]
      \makebox[0.075\textwidth][c]{\raisebox{-0.5\height}{\rotatebox{90}{ \textbf{NeRD}}}} &
      \raisebox{-0.5\height}{\includegraphics[width=0.1368707\textwidth]{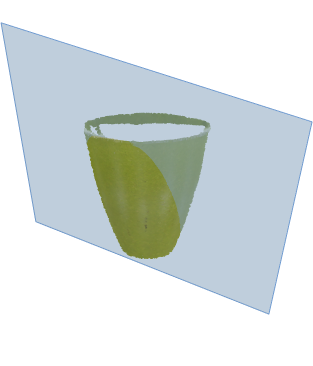}} &
      \raisebox{-0.5\height}{\includegraphics[width=0.1031996\textwidth]{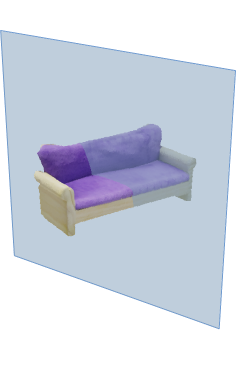}} &
      \raisebox{-0.5\height}{\includegraphics[width=0.0918302\textwidth]{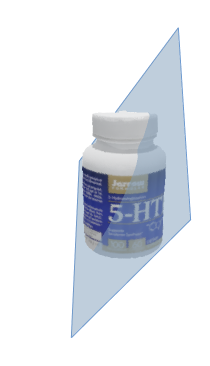}} &
      \raisebox{-0.5\height}{\includegraphics[width=0.1053860\textwidth]{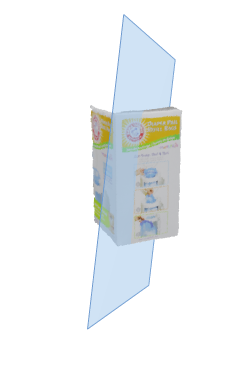}} &
      \raisebox{-0.5\height}{\includegraphics[width=0.1119453\textwidth]{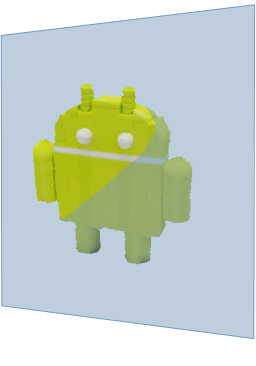}} &
      \raisebox{-0.5\height}{\includegraphics[width=0.1158809\textwidth]{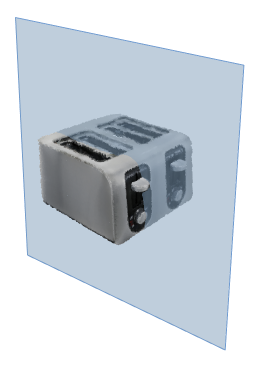}} &
      \raisebox{-0.5\height}{\includegraphics[width=0.1176301\textwidth]{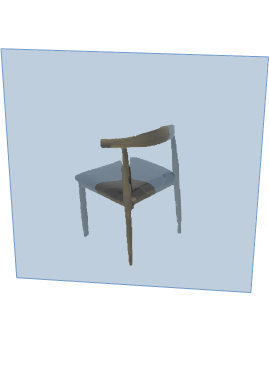}} &
      \raisebox{-0.5\height}{\includegraphics[width=0.1132572\textwidth]{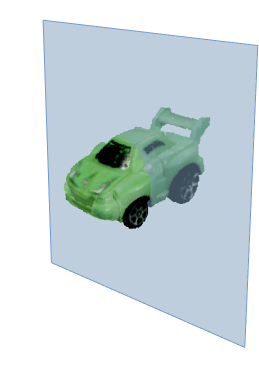}} \\
    \end{tabular}}
  \endgroup
  \caption{\textbf{Global Symmetry on Images.} We show the input image and results from our method, Reflect3D~\cite{liSymmetryStrikesBack2024}, and NeRD~\cite{zhouNeRDNeural3D2021} on GSO and OmniObject images. Since Reflect3D and NeRD do not predict a plane offset (only orientation), we use the center of the pointmap for the 3D visualization. NeRD predicts a single plane of symmetry; for Reflect3D and Ours, we show the plane with highest confidence.}
  \label{fig:qualitative_symmetry}
\end{figure*}

%% file: sec/tables/comaprison_table1_reflection.tex
\begin{table}[t]
  \centering
  \caption{\textbf{Global Symmetry from Images.} Quantitative comparison of our method against prior works. NeRD~\cite{zhouNeRDNeural3D2021} and Reflect3D~\cite{liSymmetryStrikesBack2024} only predict reflections. SymmetryNet~\cite{shiSymmetryNetLearningPredict2020} is trained on RGB-D data from YCB, and thus cannot be used on GSO and OmniObject.}
  
  \label{tab:benchmark}
  \setlength{\tabcolsep}{4pt}
  \resizebox{\columnwidth}{!}{\begin{tabular}{lc|ccc|ccc|ccc}
    \toprule
    & & \multicolumn{3}{c|}{\textbf{GSO}} & \multicolumn{3}{c|}{\textbf{OmniObject}} & \multicolumn{3}{c}{\textbf{YCB}} \\
    Method & \makecell{Unsup.}
      & F@5$\uparrow$ & F@15$\uparrow$ & GD$\downarrow$
      & F@5$\uparrow$ & F@15$\uparrow$ & GD$\downarrow$
      & F@5$\uparrow$ & F@15$\uparrow$ & GD$\downarrow$ \\
    \midrule
    \multicolumn{11}{l}{\textit{Rotational Symmetries}} \\
    SymmetryNet~\cite{shiSymmetryNetLearningPredict2020} & \xmark
      & -- & -- & -- & -- & -- & --
      & \cellcolor{tabfirst}0.398 & \cellcolor{tabsecond}0.647 & \cellcolor{tabsecond}15.2 \\
    Ours & \cmark
      & -- & -- & -- & -- & -- & --
      & \cellcolor{tabsecond}0.191 & \cellcolor{tabfirst}0.893 & \cellcolor{tabfirst}7.9 \\
    \midrule
    \multicolumn{11}{l}{\textit{Reflective Symmetries}} \\
    SymmetryNet~\cite{shiSymmetryNetLearningPredict2020} & \xmark
      & -- & -- & -- & -- & -- & --
      & \cellcolor{tabthird}0.204 & \cellcolor{tabsecond}0.581 & \cellcolor{tabfirst}16.6 \\
    NeRD~\cite{zhouNeRDNeural3D2021} & \xmark
      & \cellcolor{tabthird}0.022 & \cellcolor{tabthird}0.104 & \cellcolor{tabthird}43.1
      & \cellcolor{tabthird}0.019 & \cellcolor{tabthird}0.124 & \cellcolor{tabthird}46.5
      & \cellcolor{tabthird}0.142 & 0.323 & 34.6 \\
    Reflect3D~\cite{liSymmetryStrikesBack2024} & \xmark
      & \cellcolor{tabsecond}0.353 & \cellcolor{tabsecond}0.769 & \cellcolor{tabsecond}13.0
      & \cellcolor{tabsecond}0.122 & \cellcolor{tabsecond}0.403 & \cellcolor{tabsecond}24.4
      & \cellcolor{tabsecond}0.205 & \cellcolor{tabthird}0.435 & \cellcolor{tabthird}19.4 \\
    Ours & \cmark
      & \cellcolor{tabfirst}0.488 & \cellcolor{tabfirst}0.814 & \cellcolor{tabfirst}11.8
      & \cellcolor{tabfirst}0.240 & \cellcolor{tabfirst}0.519 & \cellcolor{tabfirst}22.7
      & \cellcolor{tabfirst}0.311 & \cellcolor{tabfirst}0.607 & \cellcolor{tabsecond}17.8 \\
    \bottomrule
  \end{tabular}}
\end{table}

%% file: sec/tables/ablations_table3.tex
\begin{table}[t]
\centering
\small
\setlength{\tabcolsep}{4pt}
\caption{\textbf{Ablation Global Symmetry Images.} Quantitative results for reflective symmetry on GSO and OmniObject.}
\label{tab:ablations}
\resizebox{1\columnwidth}{!}{\begin{tabular}{l|ccc|ccc}
\toprule
& \multicolumn{3}{c|}{\textbf{GSO}}
& \multicolumn{3}{c}{\textbf{OmniObject}} \\
& F@5$\uparrow$ & F@15$\uparrow$ & GD$\downarrow$
& F@5$\uparrow$ & F@15$\uparrow$ & GD$\downarrow$ \\
\midrule
Ours
& 0.488 & 0.814 & 11.8
& 0.240 & 0.519 & \cellcolor{tabfirst}22.7 \\
\midrule
\multicolumn{7}{l}{\textit{DINO features}} \\
\quad dropout $= 0.0$ (vs $0.4$)
& 0.387 & 0.745 & 15.3
& 0.237 & 0.516 & \cellcolor{tabthird}23.6 \\
\quad dropout $= 0.2$ (vs $0.4$)
& 0.496 & 0.818 & \cellcolor{tabsecond}11.5
& \cellcolor{tabsecond}0.242 & 0.528 & 23.6 \\
\quad dropout $= 0.6$ (vs $0.4$)
& 0.504 & \cellcolor{tabthird}0.823 & 11.9
& 0.232 & 0.496 & 25.7 \\
\quad dropout $= 0.8$ (vs $0.4$)
& 0.485 & 0.786 & 12.7
& 0.219 & 0.494 & 24.1 \\
\quad dropout $= 1.0$ (no DINO)
& 0.385 & 0.678 & 17.8
& 0.139 & 0.326 & 34.4 \\
\midrule
\multicolumn{7}{l}{\textit{Query aggregation}} \\
\quad mean (vs softmin)
& 0.155 & 0.329 & 32.0
& 0.080 & 0.185 & 41.2 \\
\quad no gate 
& \cellcolor{tabsecond}0.523 & 0.816 & 12.2
& \cellcolor{tabfirst}0.254 & \cellcolor{tabsecond}0.540 & 25.4 \\
\midrule
\multicolumn{7}{l}{\textit{Anchor loss}} \\
\quad weight $= 0$ (vs $1.0$)
& 0.149 & 0.345 & 25.8
& 0.063 & 0.181 & 40.7 \\
\quad weight $= 0.1$ (vs $1.0$)
& 0.377 & 0.613 & 19.0
& 0.167 & 0.372 & 31.3 \\
\midrule
\multicolumn{7}{l}{\textit{Confidence weight}} \\
\quad weight $= 1.0$ (vs $0.1$)
& 0.411 & 0.786 & 13.2
& 0.208 & 0.505 & 26.3 \\
\midrule
\multicolumn{7}{l}{\textit{Number of queries}} \\
\quad $Q = 4$ (vs $16$)
& 0.408 & 0.698 & 16.2
& 0.200 & 0.439 & 27.5 \\
\quad $Q = 8$ (vs $16$)
& 0.495 & 0.785 & 12.8
& 0.225 & 0.482 & 25.7 \\
\quad $Q = 32$ (vs $16$)
& \cellcolor{tabfirst}0.548 & \cellcolor{tabfirst}0.841 & \cellcolor{tabthird}11.6
& 0.236 & 0.517 & 24.5 \\
\midrule
\multicolumn{7}{l}{\textit{Pointmap normalization}} \\
\quad No normalization
& 0.153 & 0.508 & 20.0
& 0.081 & 0.269 & 33.1 \\
\midrule
\multicolumn{7}{l}{\textit{Training set size}} \\
\quad $2$K objects (vs $6$K)
& 0.378 & 0.780 & 14.1
& \cellcolor{tabthird}0.241 & \cellcolor{tabfirst}0.543 & \cellcolor{tabsecond}23.4 \\
\quad $4$K objects (vs $6$K)
& \cellcolor{tabthird}0.507 & \cellcolor{tabsecond}0.826 & \cellcolor{tabfirst}11.4
& 0.240 & \cellcolor{tabthird}0.529 & 23.8 \\
\bottomrule
\end{tabular}}
\end{table}

%% file: sec/figures/comparison_pointcloud/comparison_pointcloud.tex
\begin{figure*}[t]
  \centering
  \begingroup

  \newcommand{\comparisonpanel}[5]{\node[inner sep=0pt] at (#1,#2) {\includegraphics[
        height=#3\textwidth,
        trim={#4},clip
      ]{#5}};}

  \resizebox{0.95\linewidth}{!}{\begin{tikzpicture}[x=\textwidth,y=\textwidth]
      \path[use as bounding box] (0,0) rectangle (1,0.581542);

      \tikzset{
        comparisondivider/.style={
          gray!60,
          line width=0.35pt,
          dash pattern=on 2pt off 1.6pt
        },
        methodlabel/.style={
          rotate=90,
          font=\fontfamily{ptm}\selectfont\bfseries\small,
          inner sep=0pt
        }
      }

      \node[methodlabel] at (0.026865,0.505689) {Ours};
      \node[methodlabel] at (0.026865,0.366625) {Je et al.};

      \comparisonpanel{0.124210}{0.505689}{0.128951}
        {637bp 393bp 648bp 424bp}
        {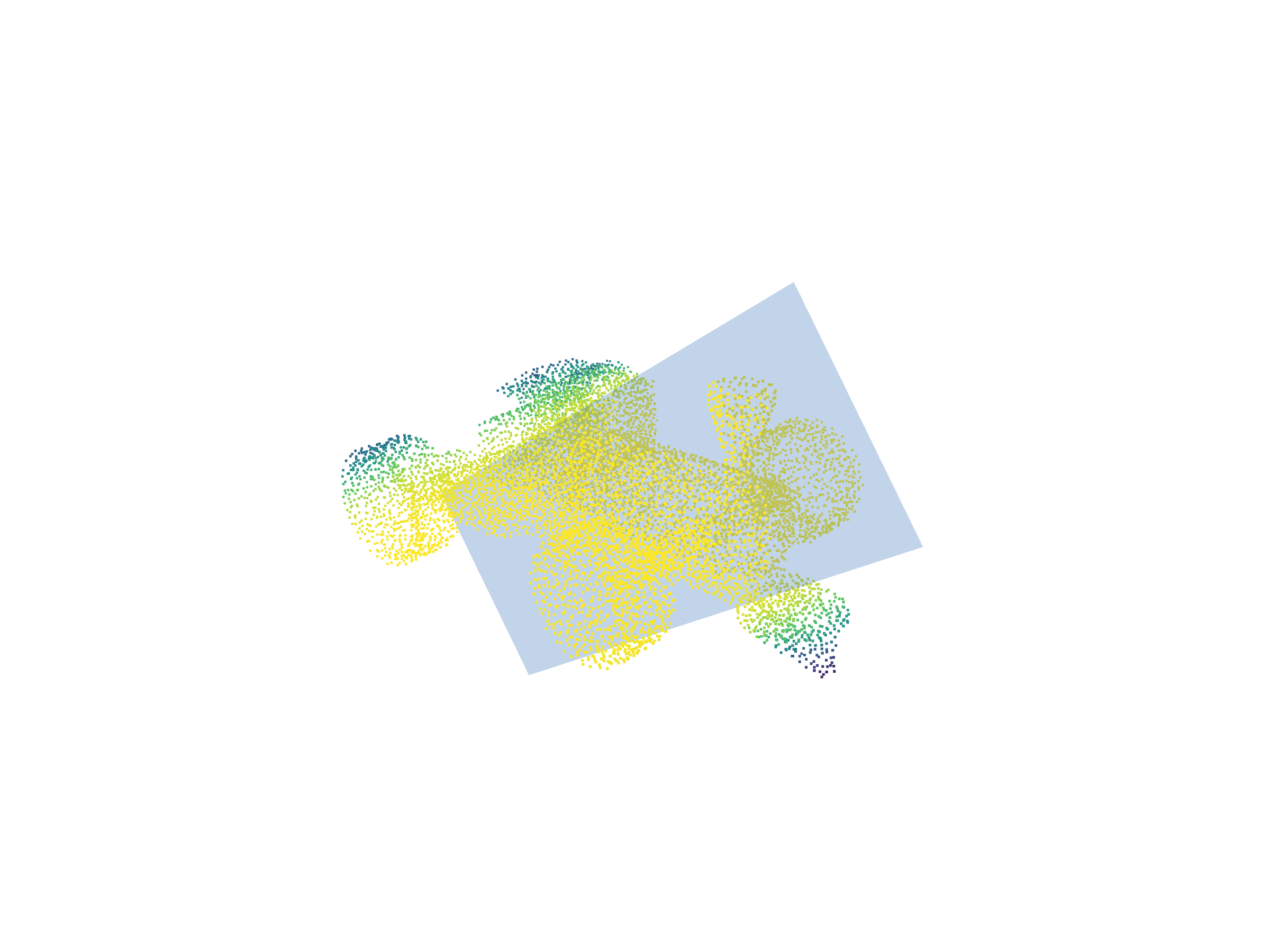}
      \comparisonpanel{0.277813}{0.505689}{0.128951}
        {637bp 393bp 648bp 424bp}
        {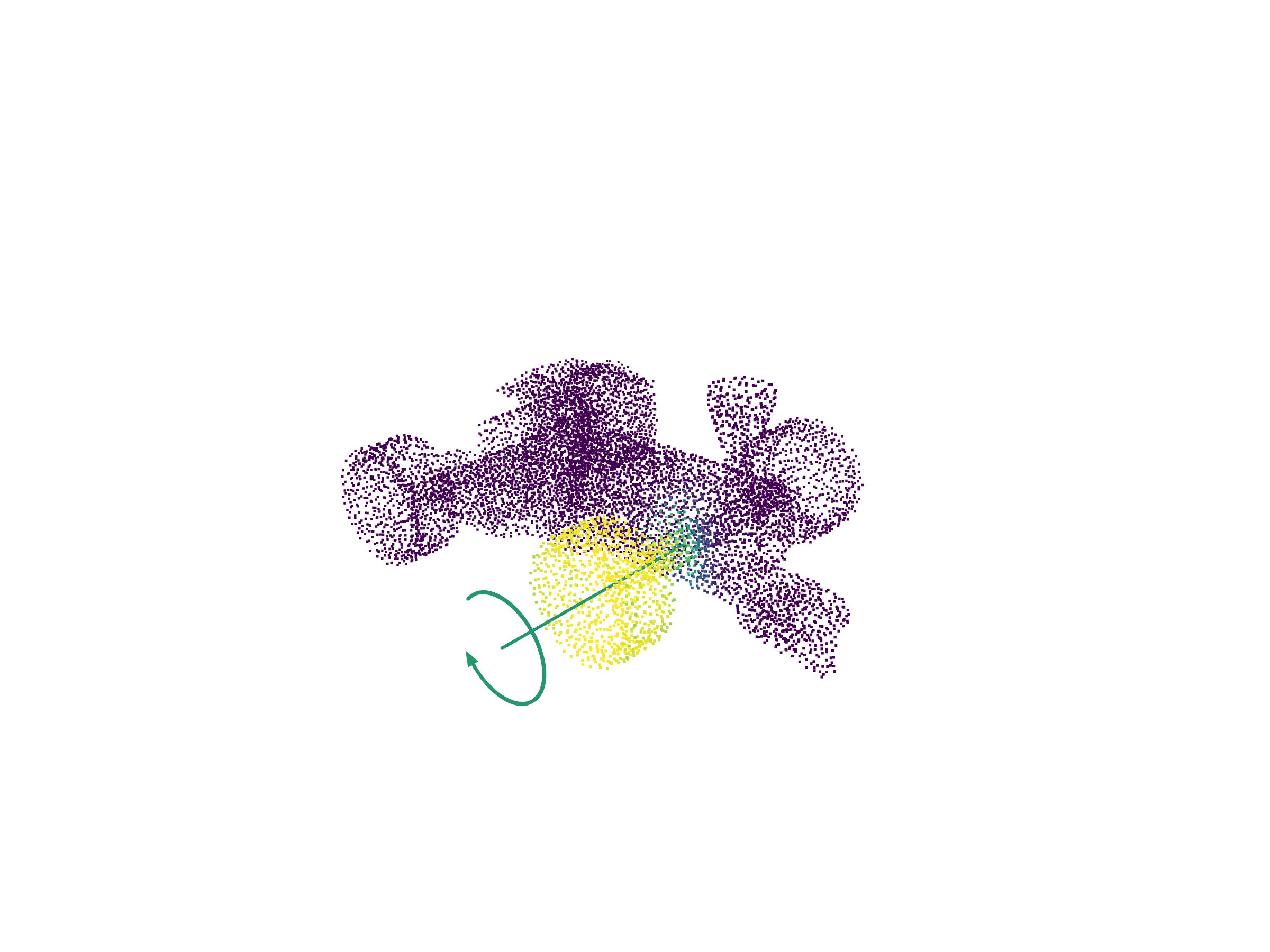}
      \comparisonpanel{0.431416}{0.505689}{0.128951}
        {637bp 393bp 648bp 424bp}
        {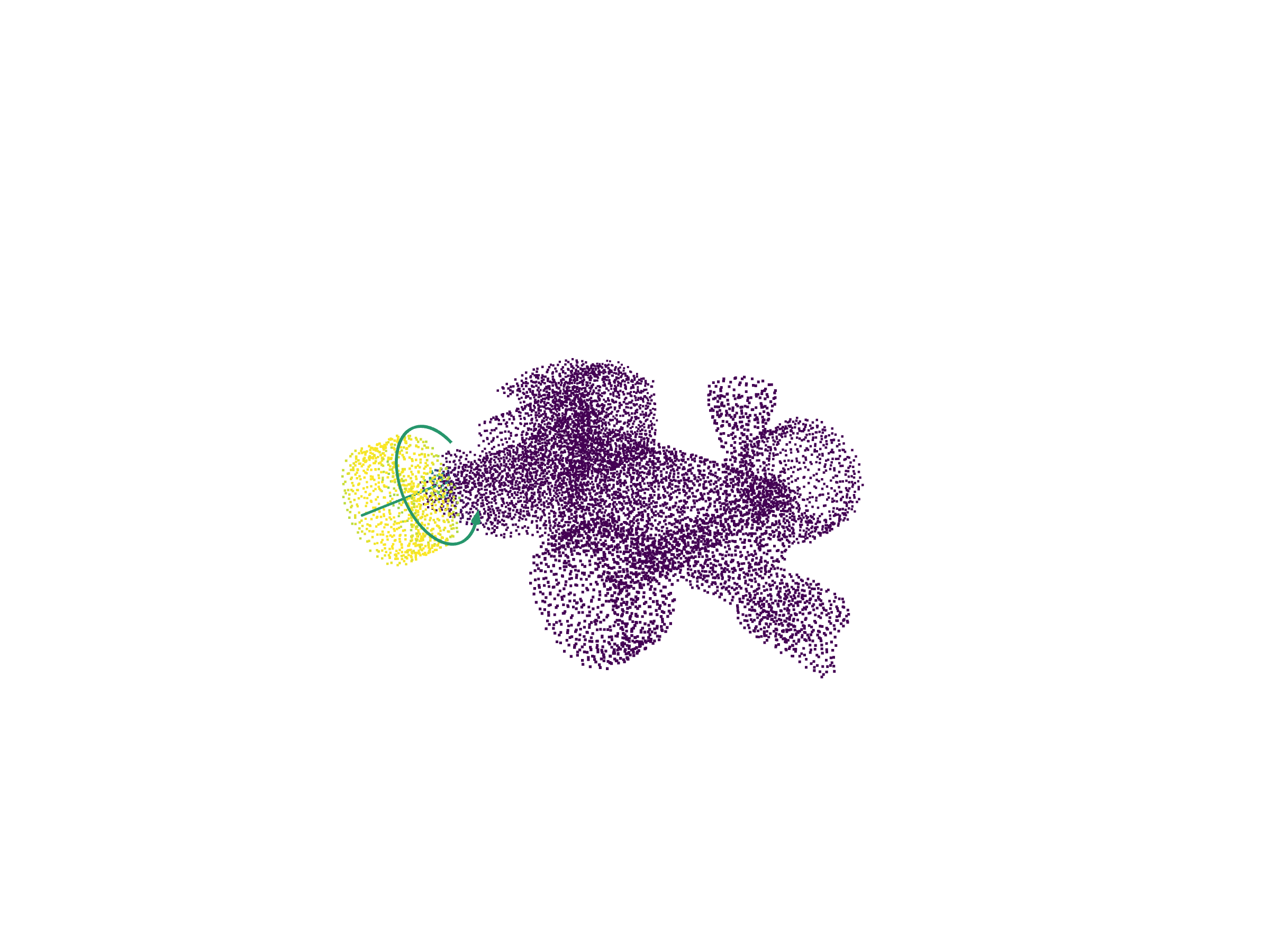}
      \comparisonpanel{0.585019}{0.505689}{0.128951}
        {637bp 393bp 648bp 424bp}
        {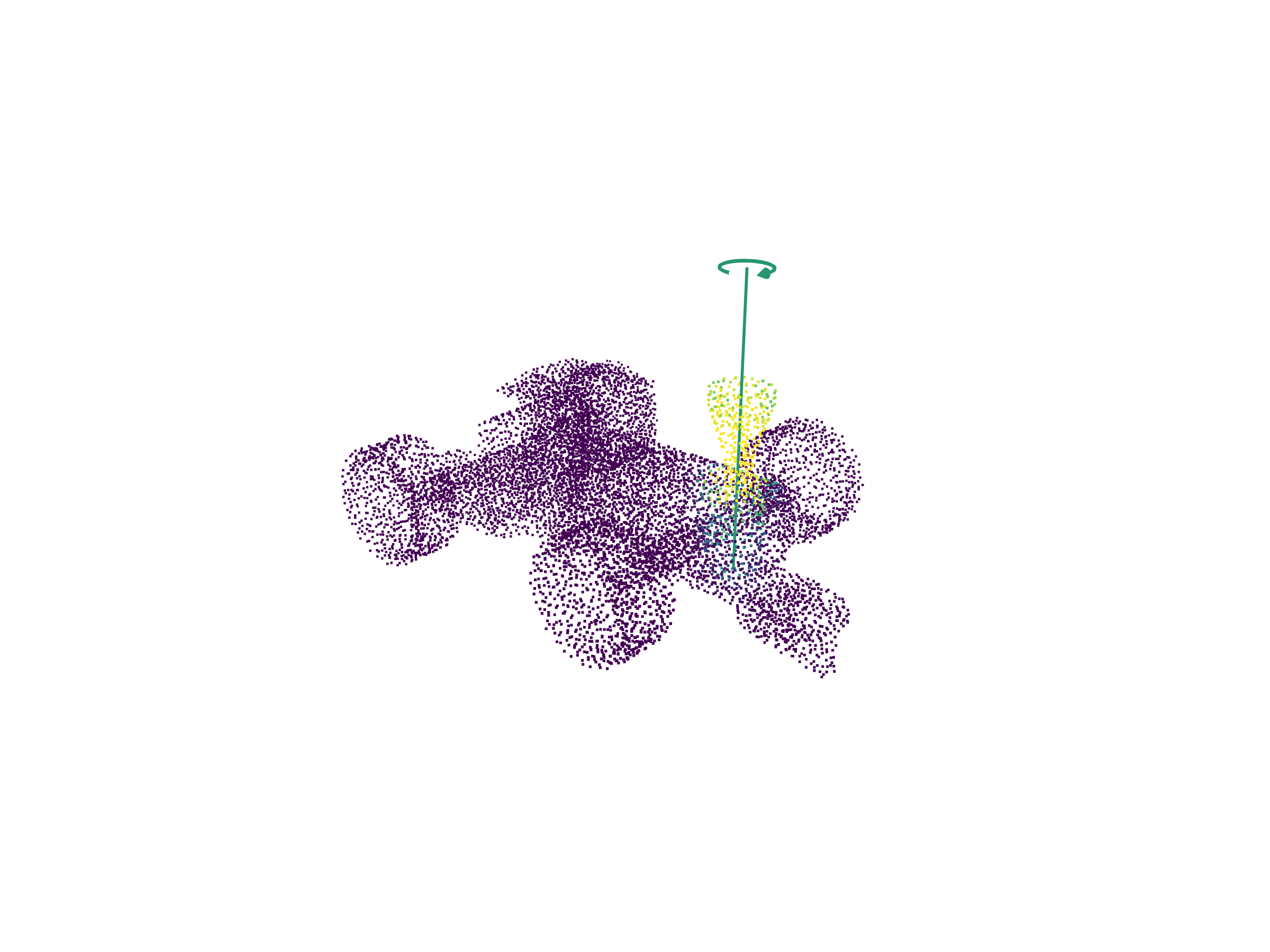}

      \comparisonpanel{0.277813}{0.366625}{0.128951}
        {637bp 393bp 648bp 424bp}
        {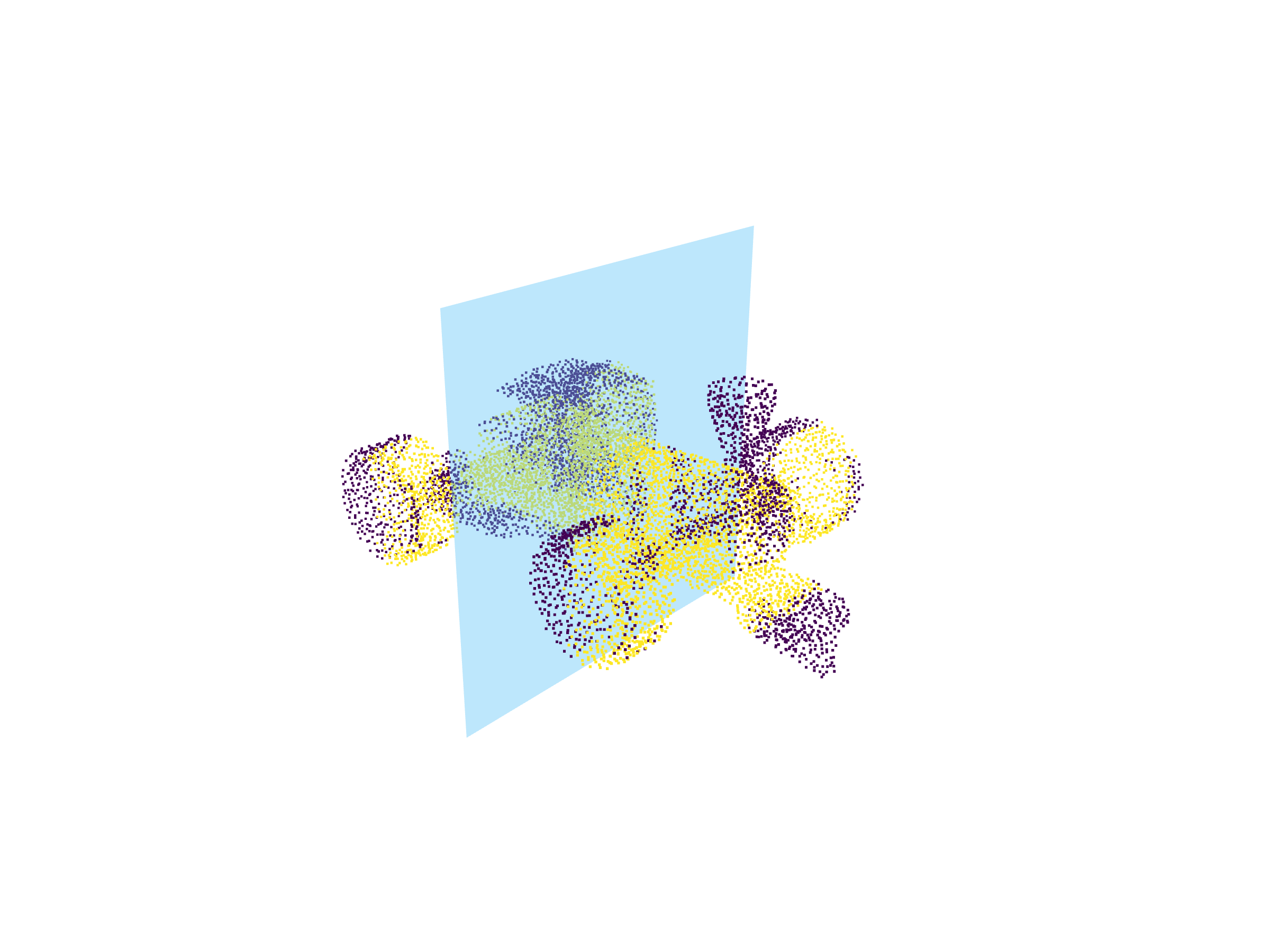}
      \comparisonpanel{0.431416}{0.366625}{0.128951}
        {637bp 393bp 648bp 424bp}
        {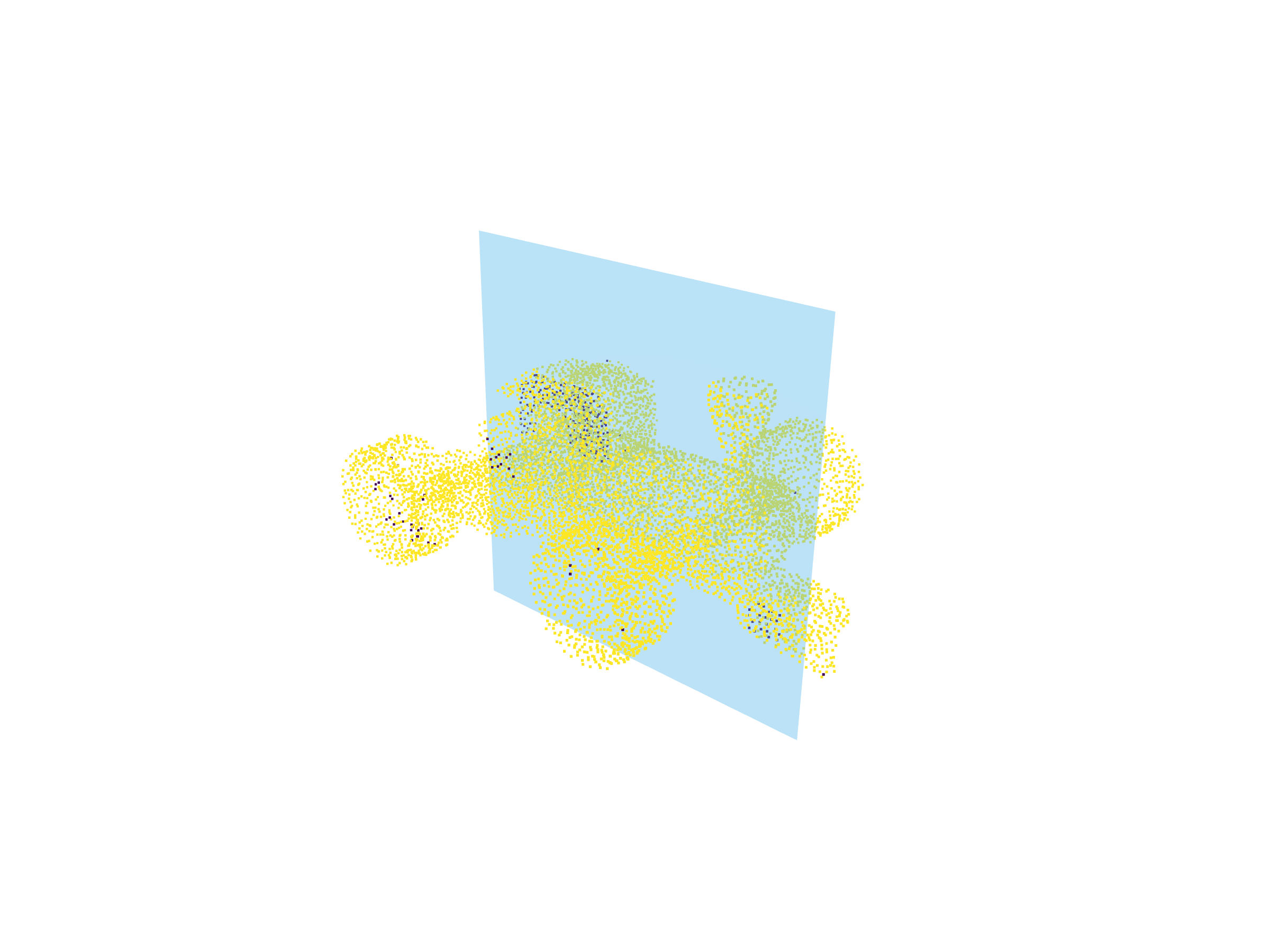}

      \comparisonpanel{0.736094}{0.505689}{0.128951}
        {363bp 75bp 796bp 43bp}
        {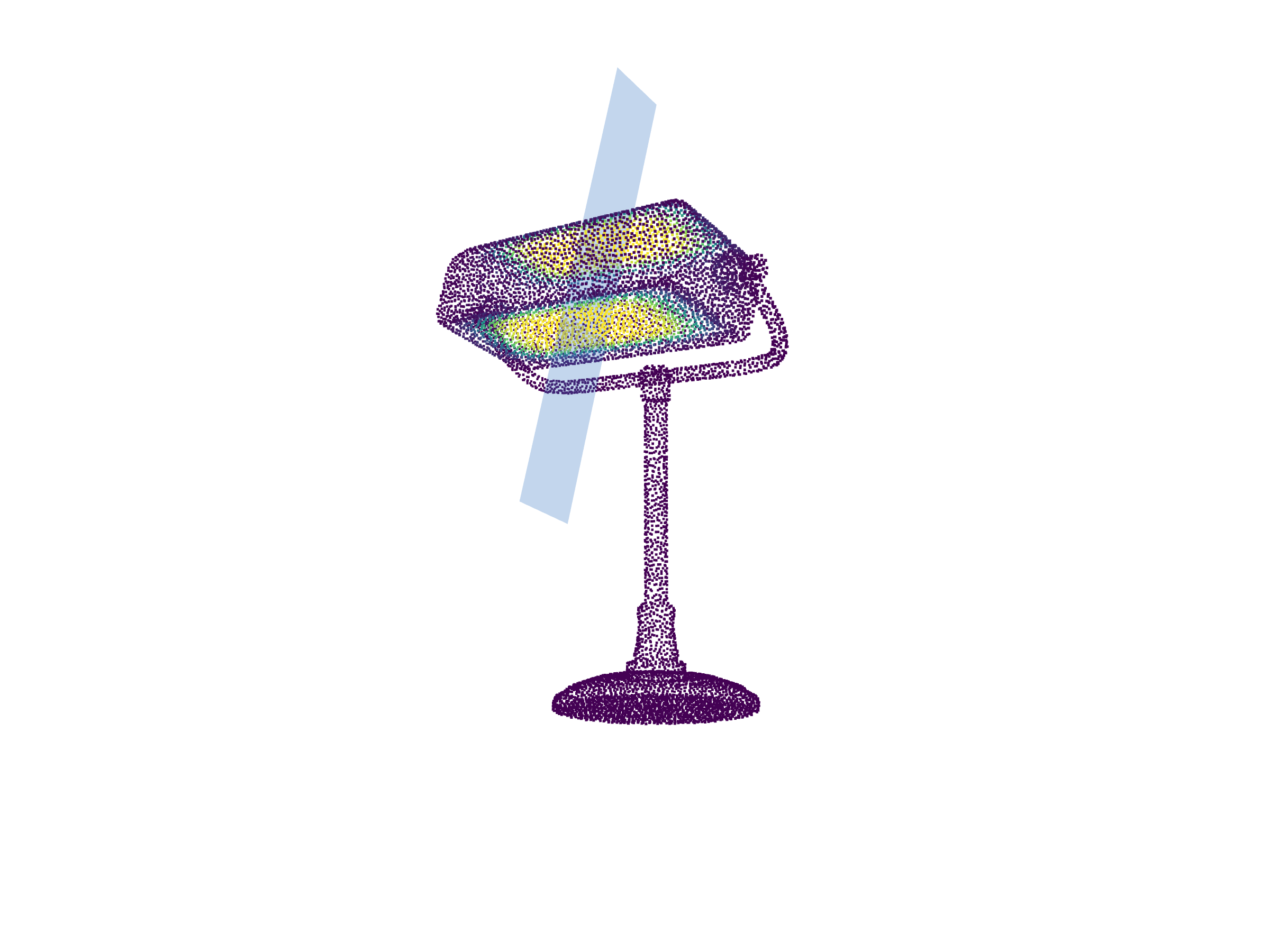}
      \comparisonpanel{0.839128}{0.505689}{0.128951}
        {363bp 75bp 796bp 43bp}
        {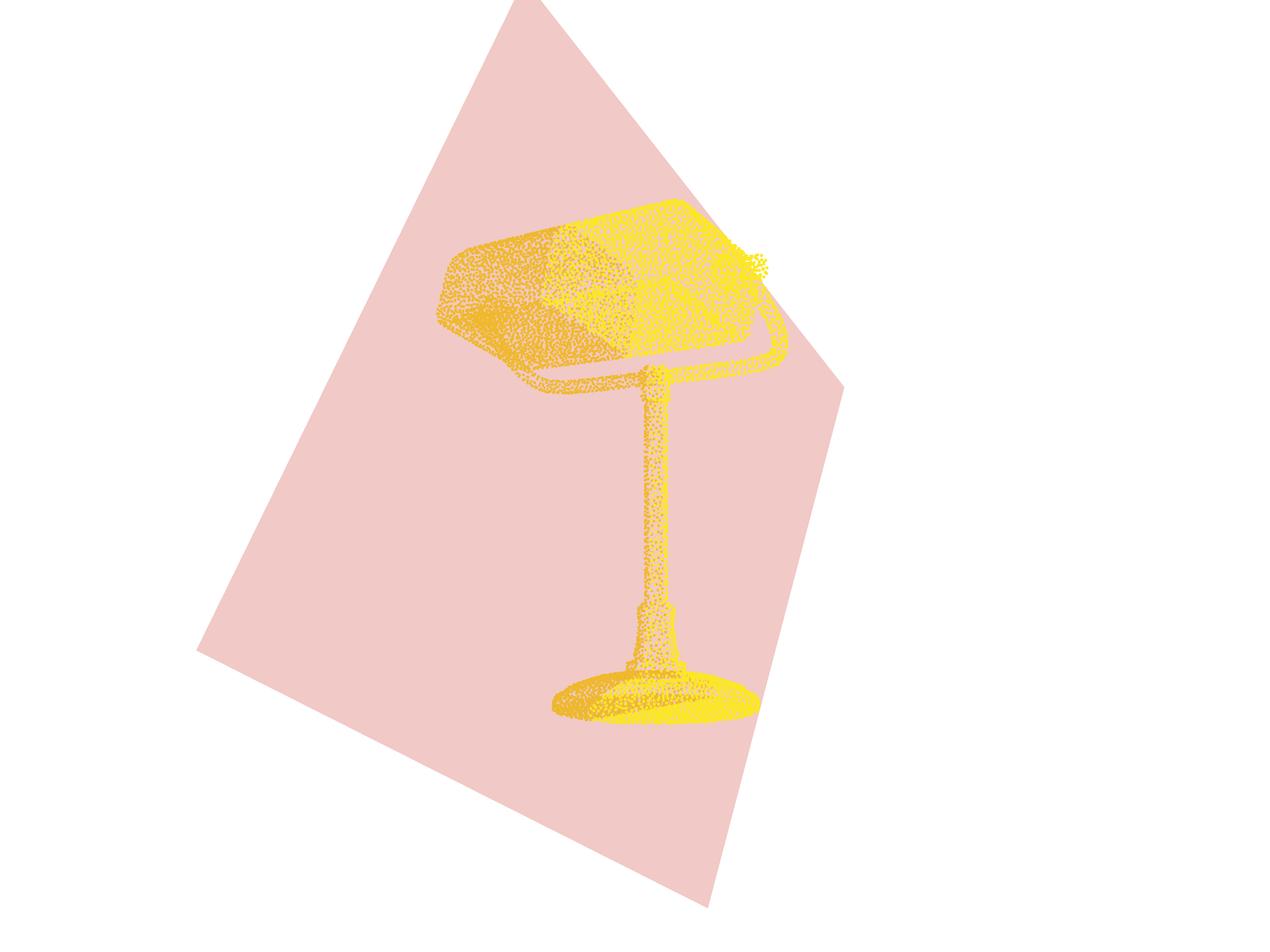}
      \comparisonpanel{0.942162}{0.505689}{0.128951}
        {363bp 75bp 796bp 43bp}
        {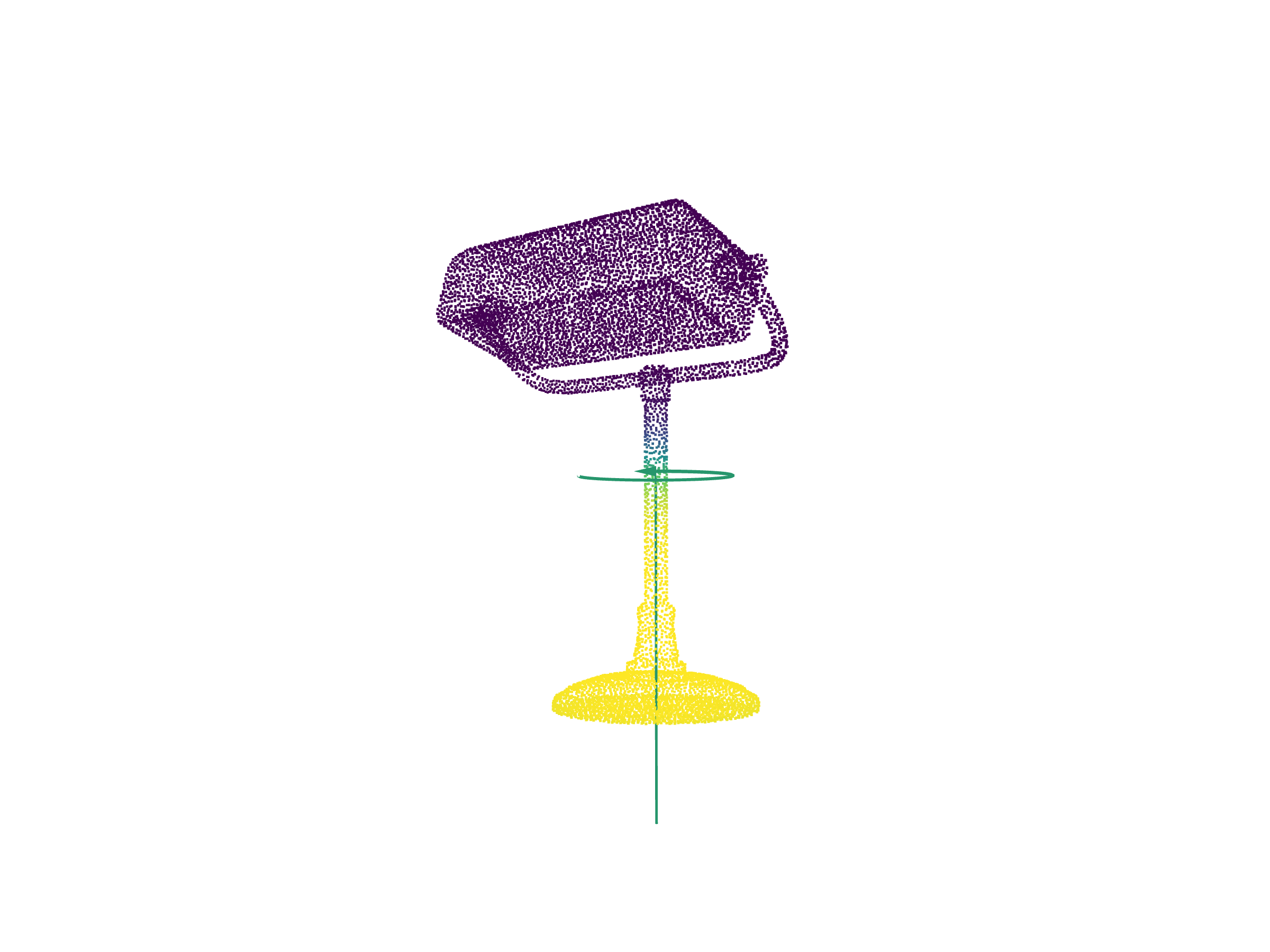}

      \comparisonpanel{0.736094}{0.366625}{0.128951}
        {363bp 75bp 796bp 43bp}
        {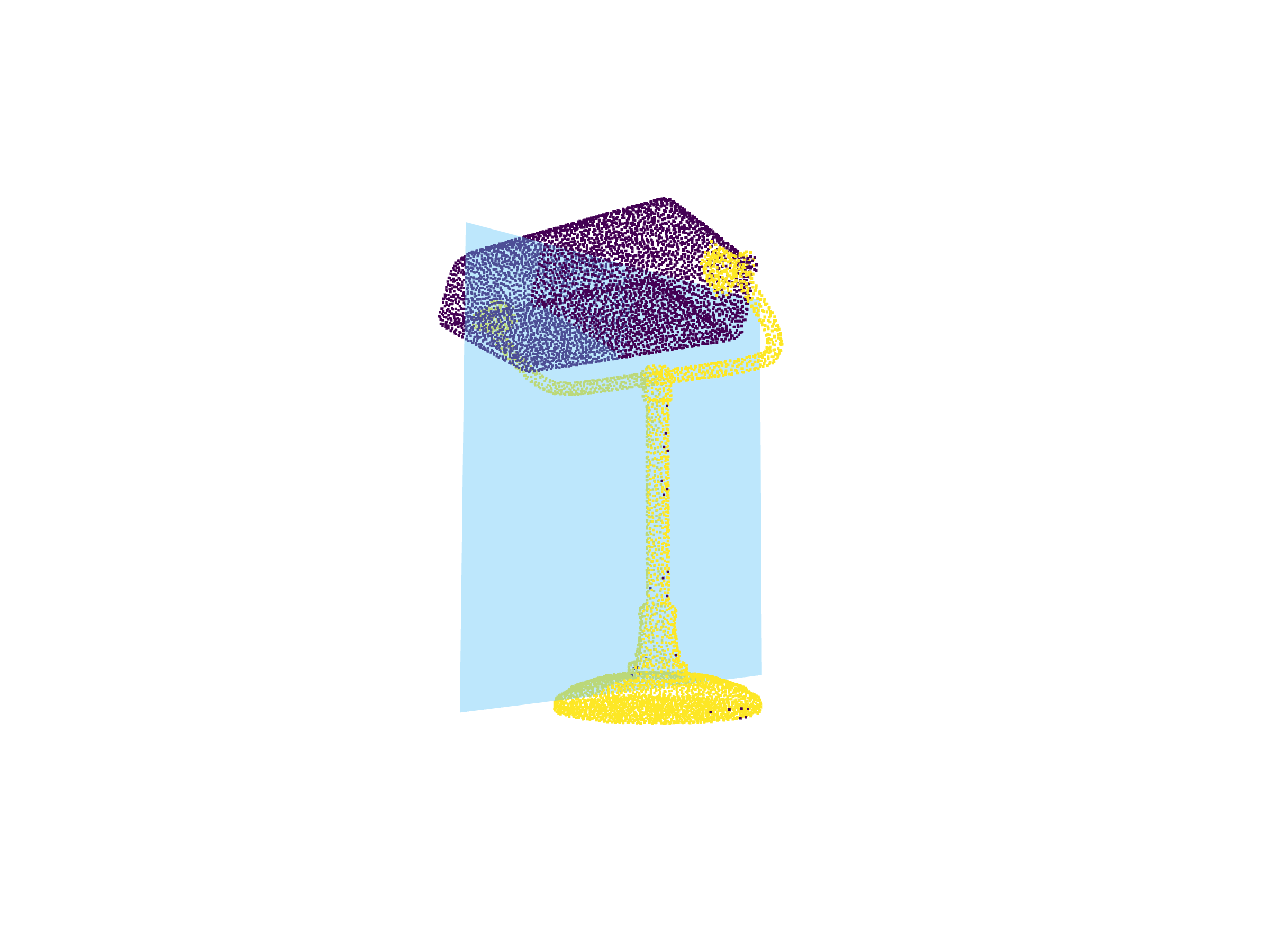}
      \comparisonpanel{0.839128}{0.366625}{0.128951}
        {363bp 75bp 796bp 43bp}
        {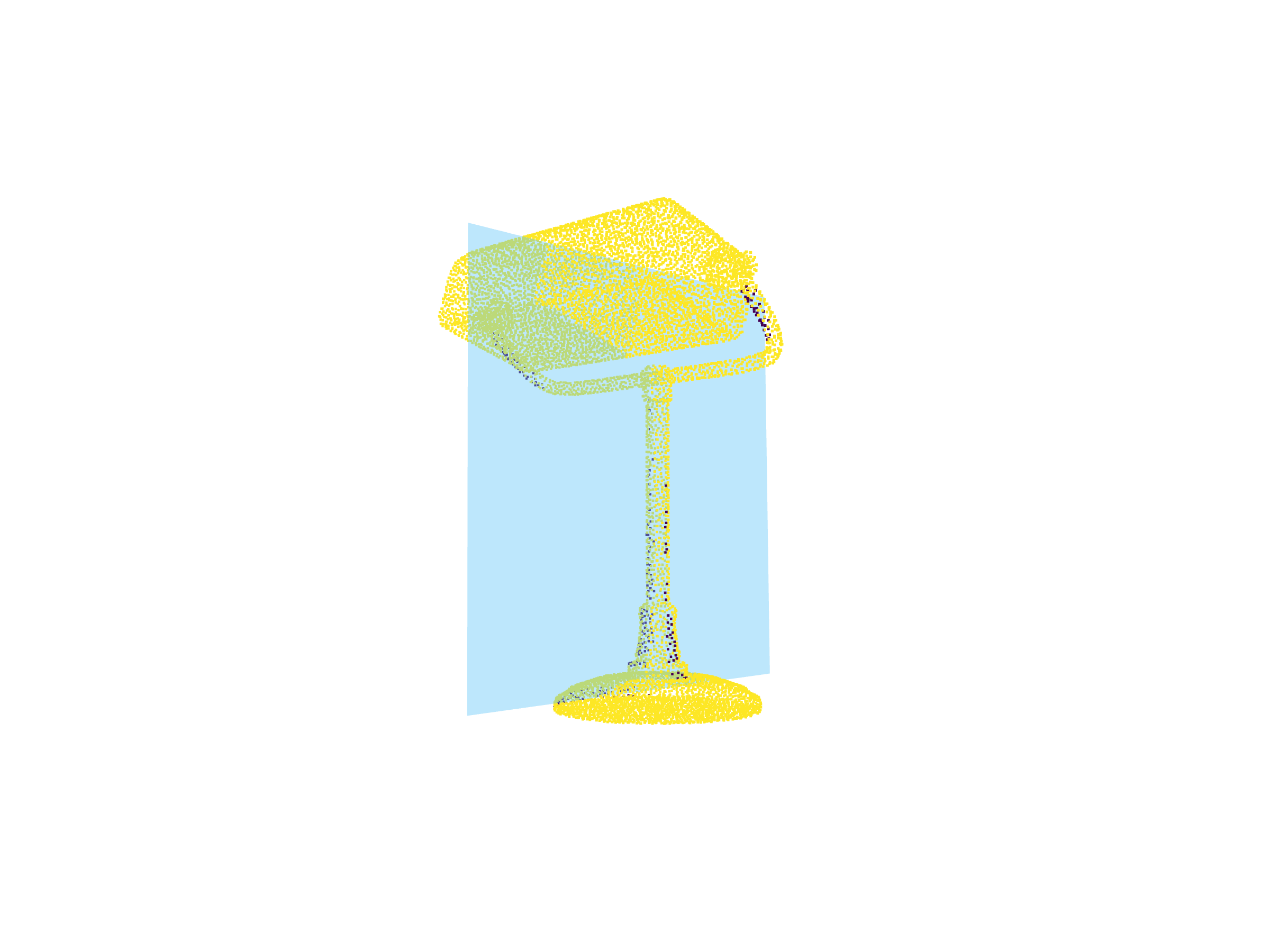}
      \comparisonpanel{0.942162}{0.366625}{0.128951}
        {363bp 75bp 796bp 43bp}
        {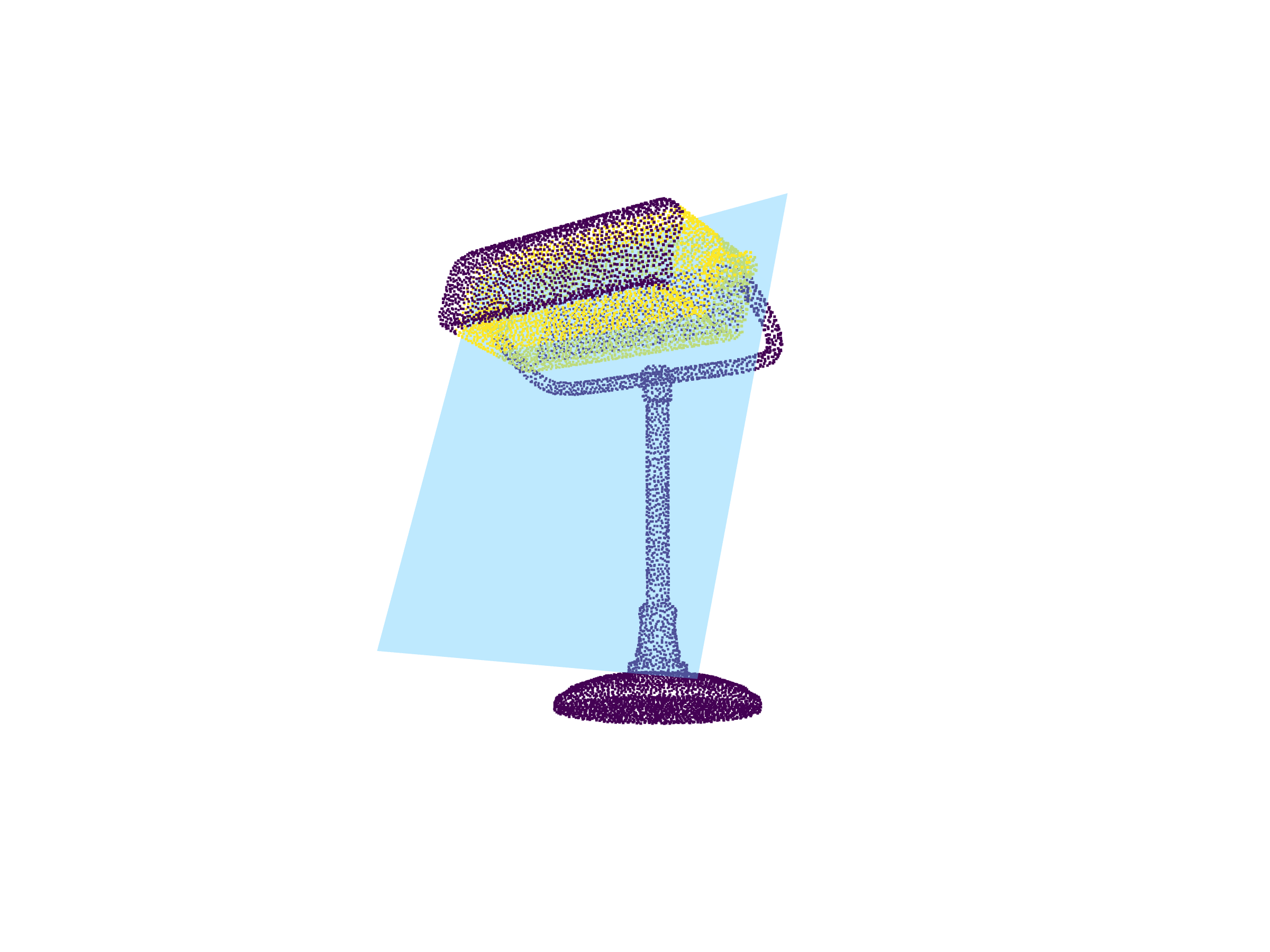}

      \draw[comparisondivider]
        (0.673198,0.570164) -- (0.673198,0.302149);

      \node[methodlabel] at (0.026865,0.214918) {Ours};
      \node[methodlabel] at (0.026865,0.075853) {Je et al.};

      \comparisonpanel{0.118521}{0.214918}{0.128951}
        {617bp 171bp 652bp 340bp}
        {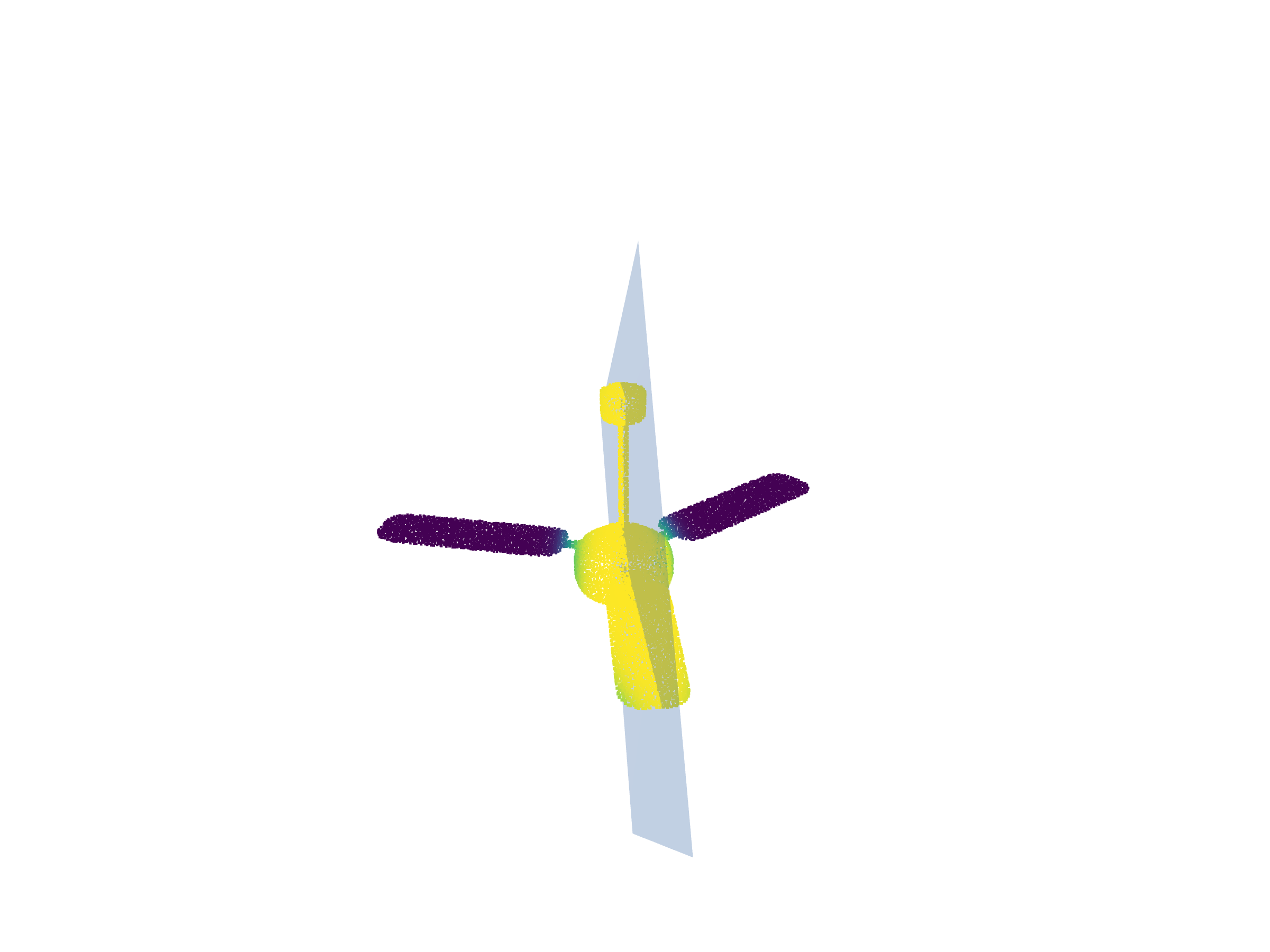}
      \comparisonpanel{0.239254}{0.214918}{0.128951}
        {617bp 171bp 652bp 340bp}
        {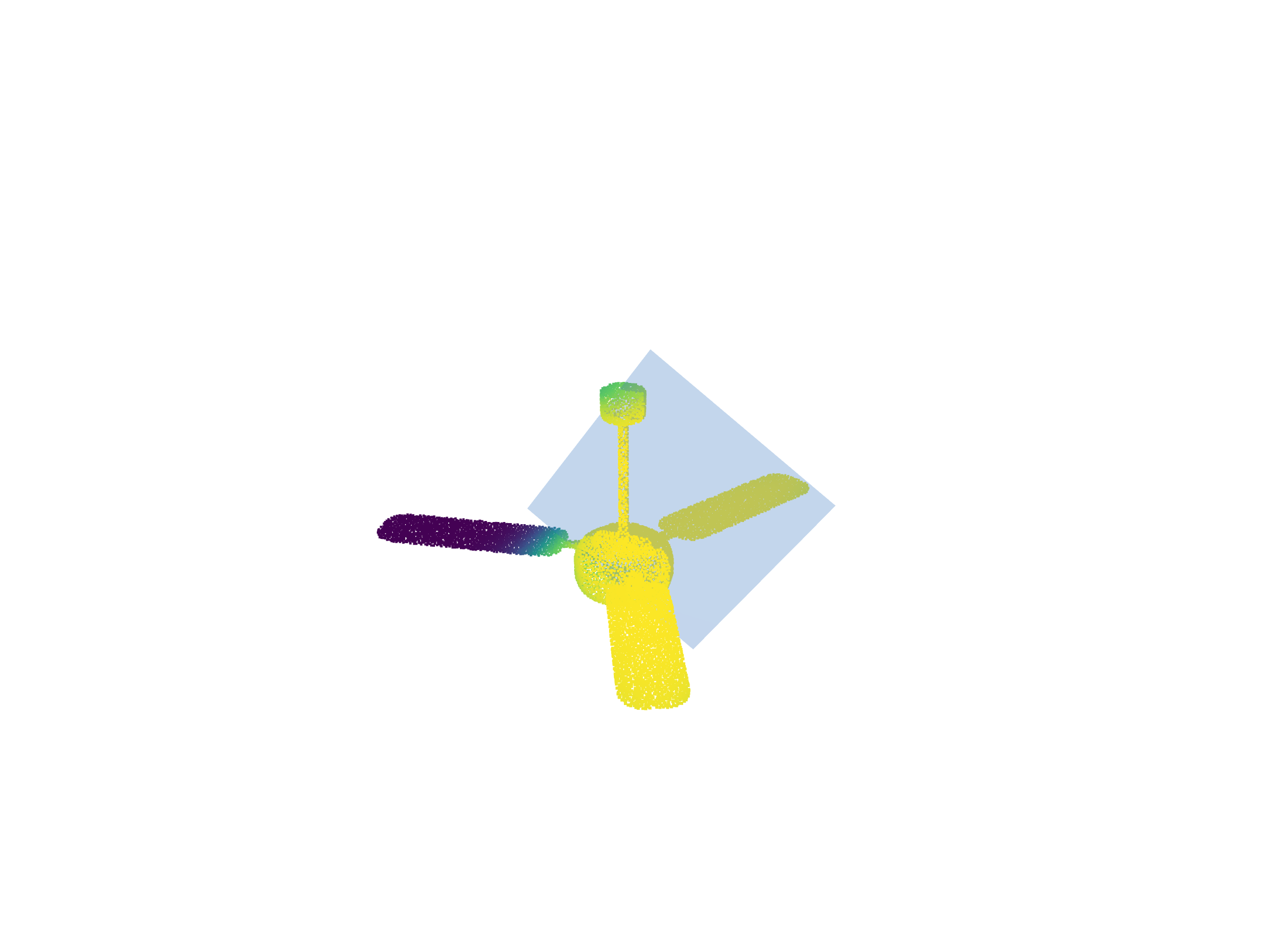}
      \comparisonpanel{0.359987}{0.214918}{0.128951}
        {617bp 171bp 652bp 340bp}
        {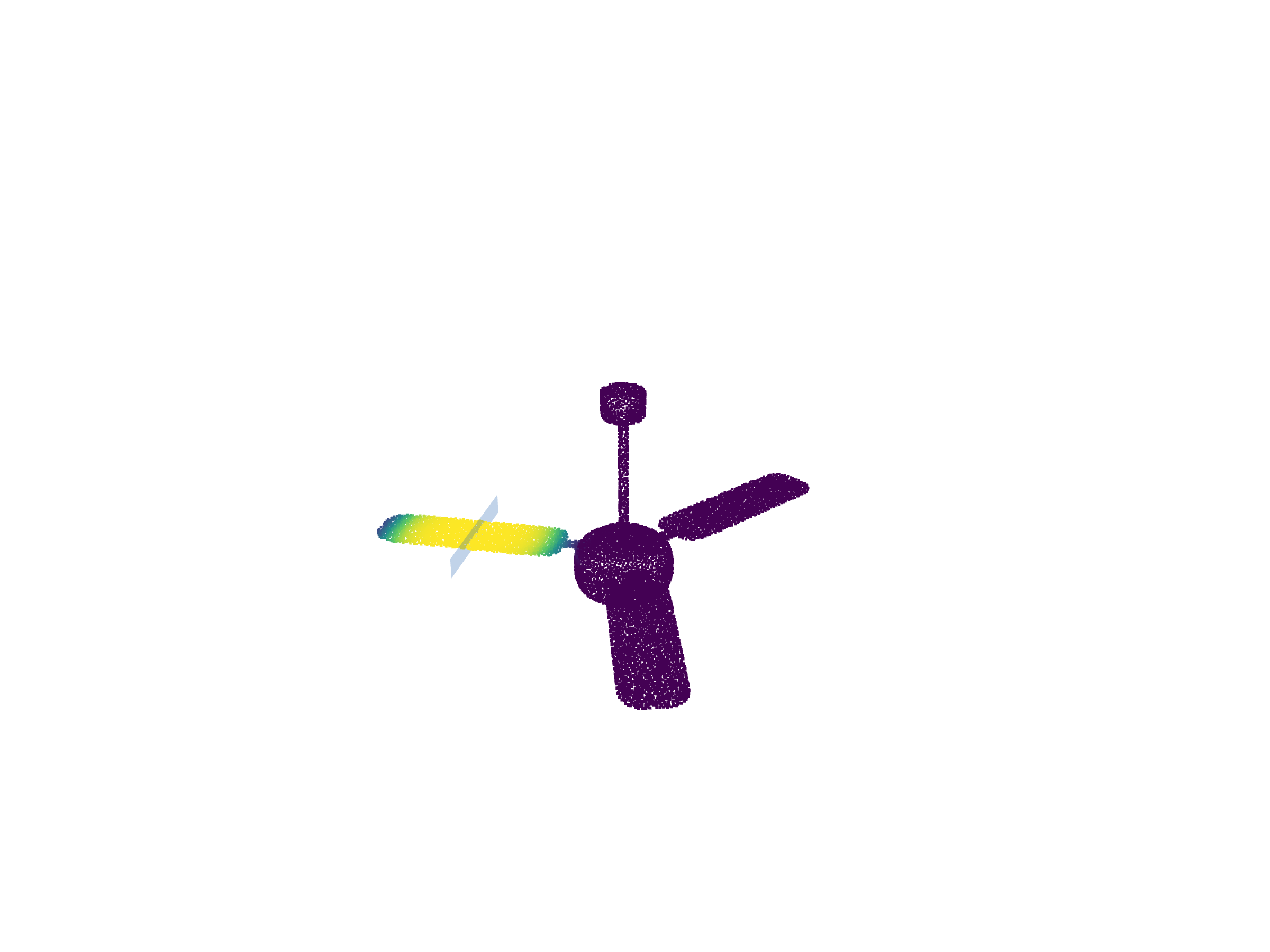}
      \comparisonpanel{0.480721}{0.214918}{0.128951}
        {617bp 171bp 652bp 340bp}
        {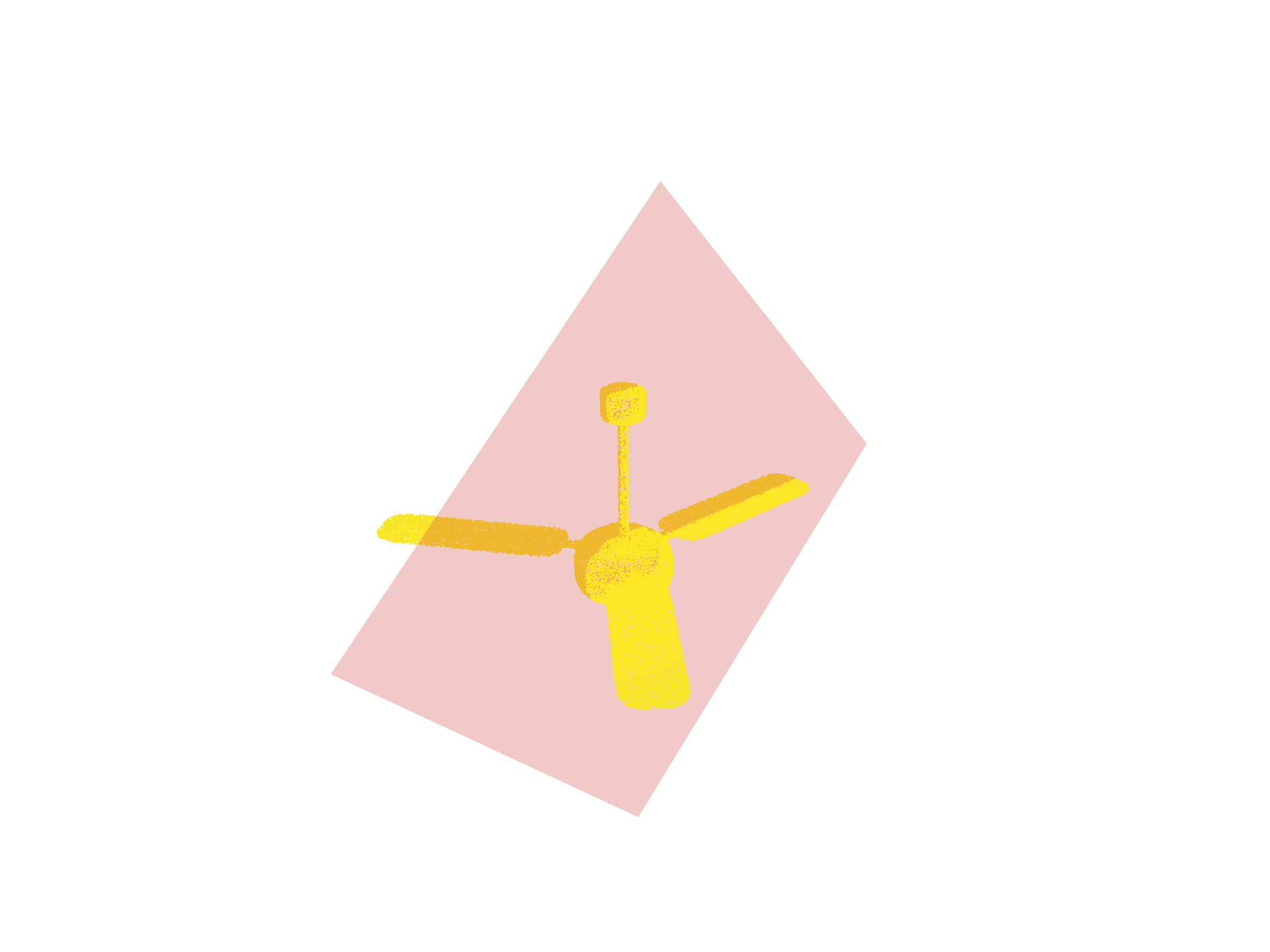}
      \comparisonpanel{0.601454}{0.214918}{0.128951}
        {617bp 171bp 652bp 340bp}
        {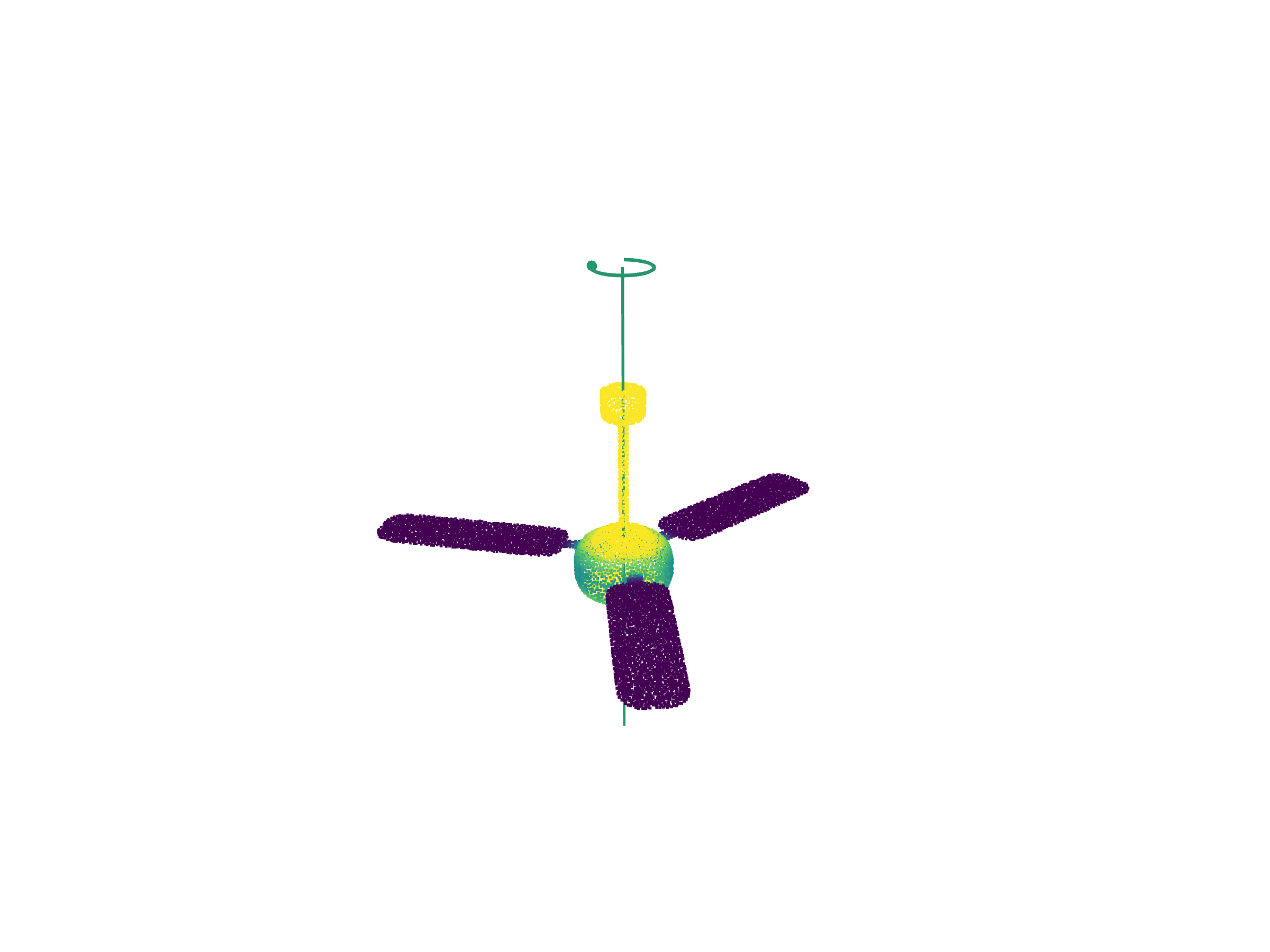}

      \comparisonpanel{0.239254}{0.075853}{0.128951}
        {617bp 171bp 652bp 340bp}
        {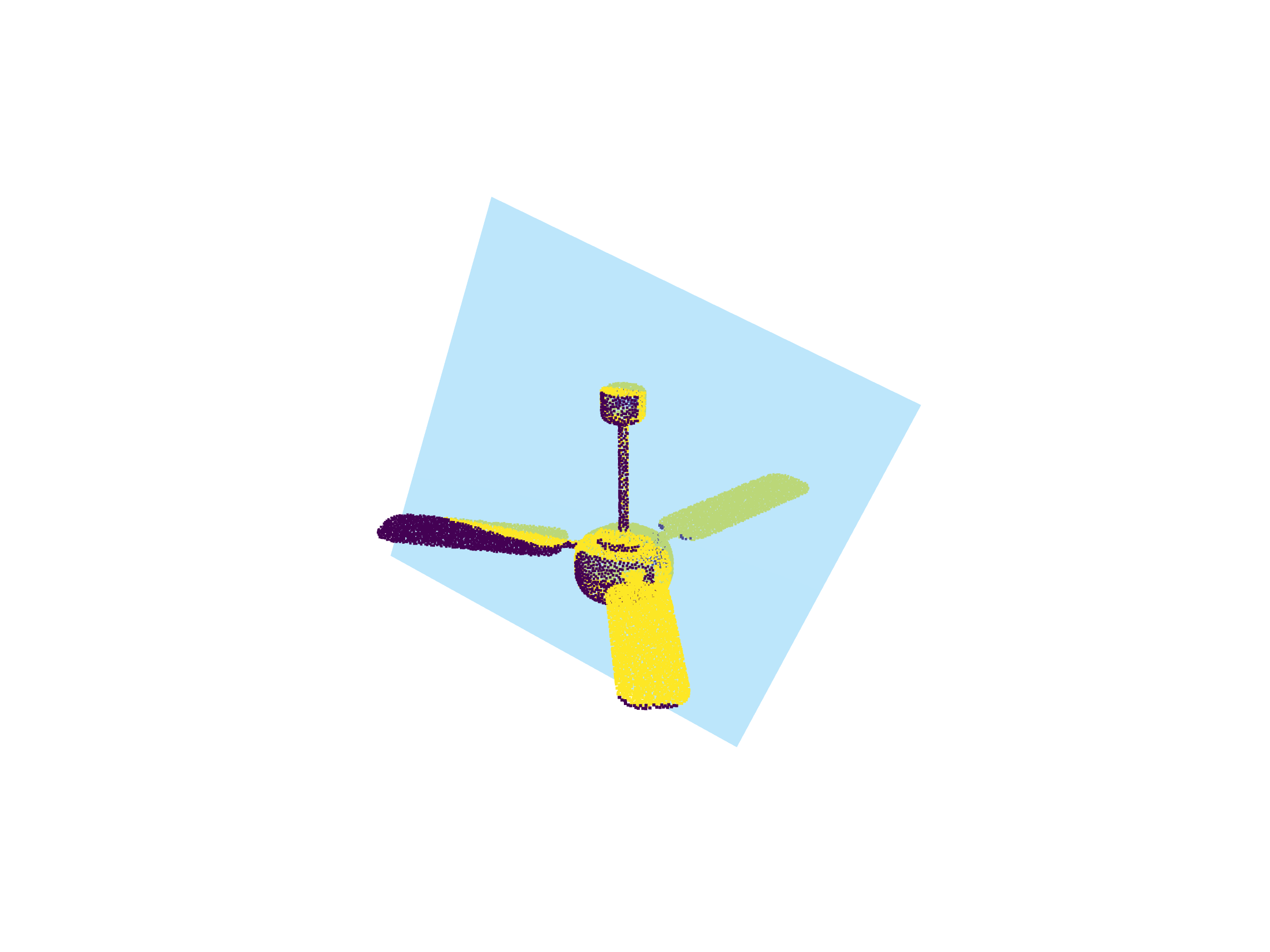}
      \comparisonpanel{0.359987}{0.075853}{0.128951}
        {617bp 171bp 652bp 340bp}
        {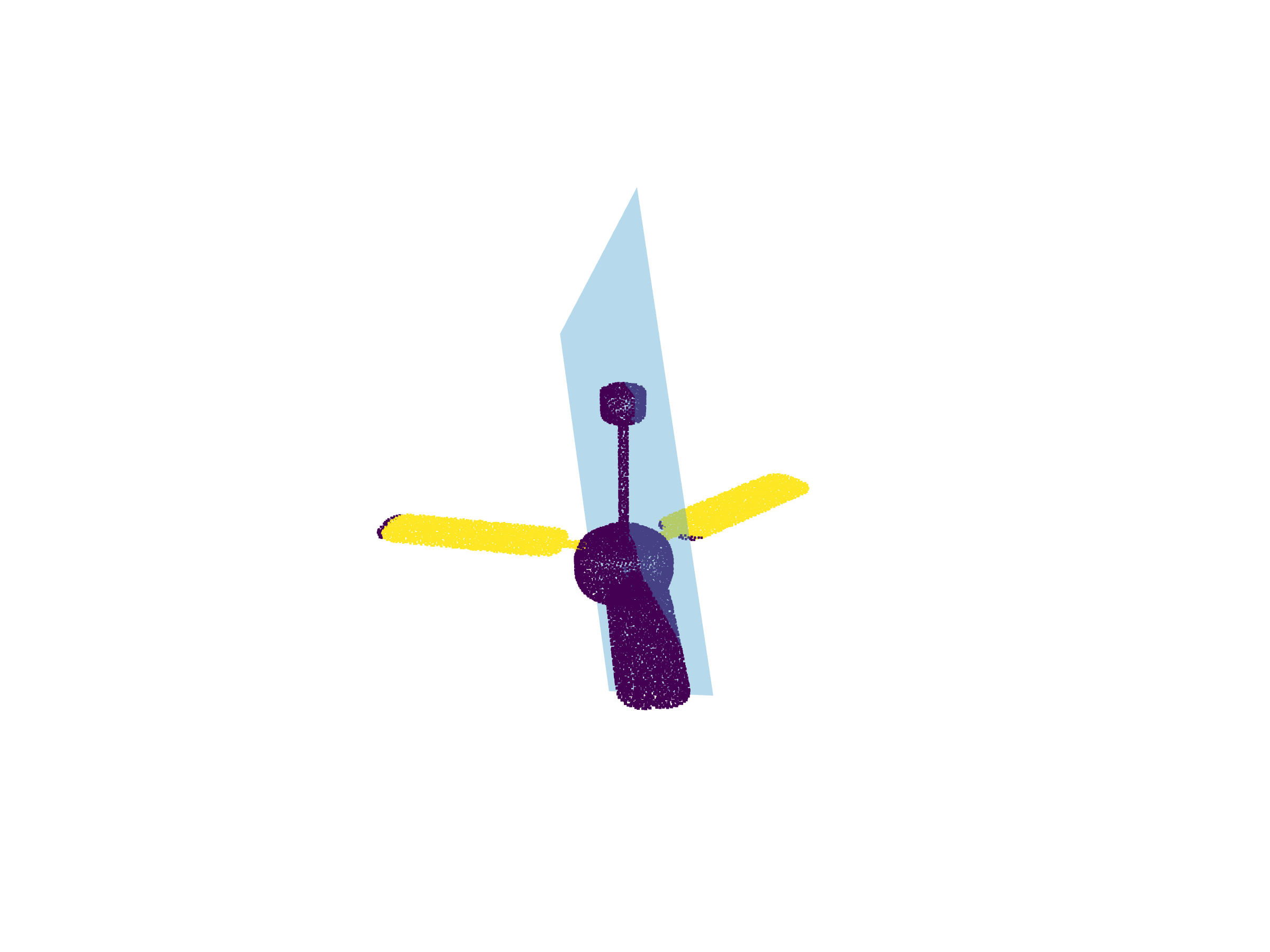}
      \comparisonpanel{0.480721}{0.075853}{0.128951}
        {617bp 171bp 652bp 340bp}
        {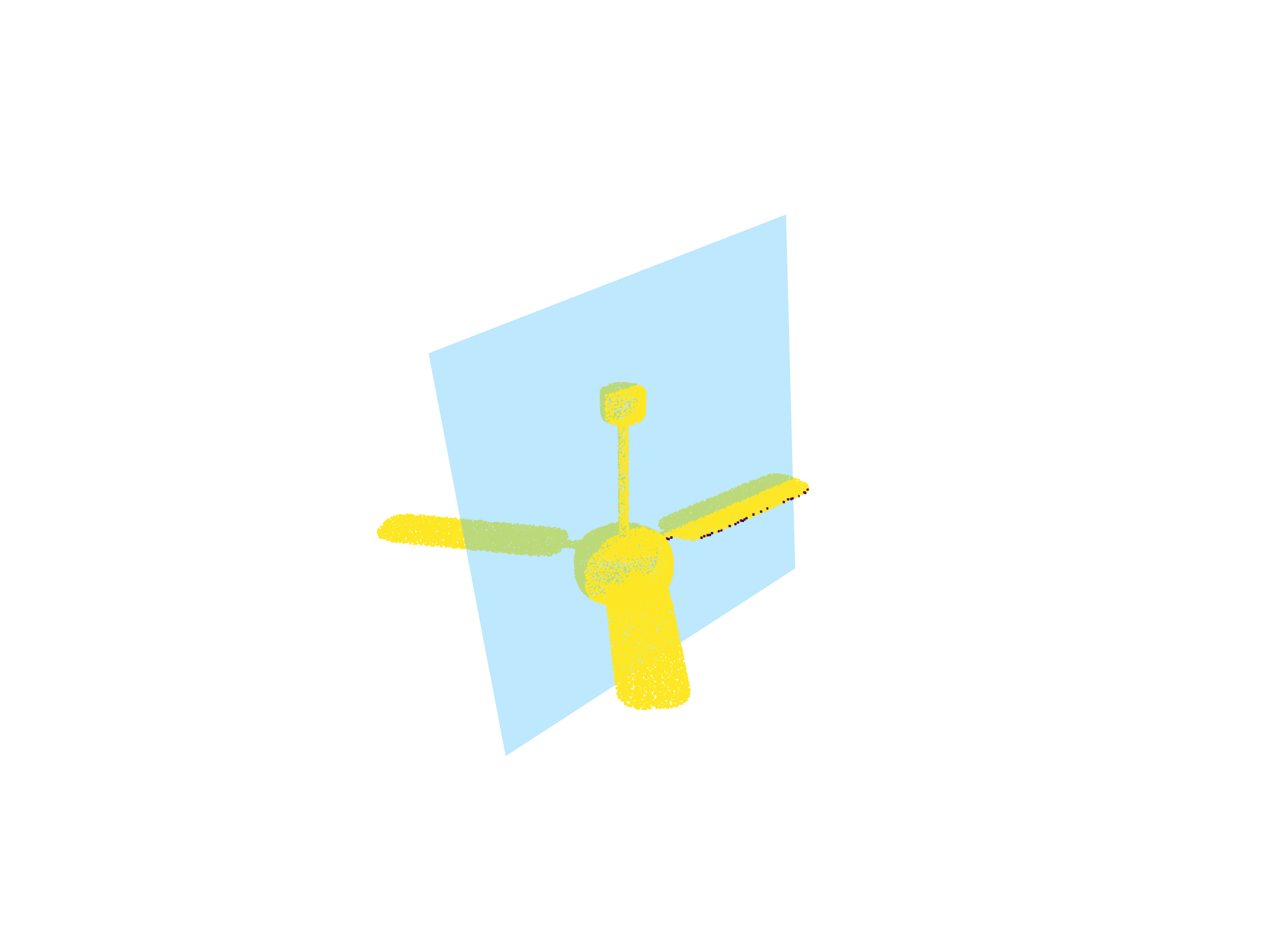}

      \comparisonpanel{0.775917}{0.214918}{0.128951}
        {635bp 317bp 755bp 272bp}
        {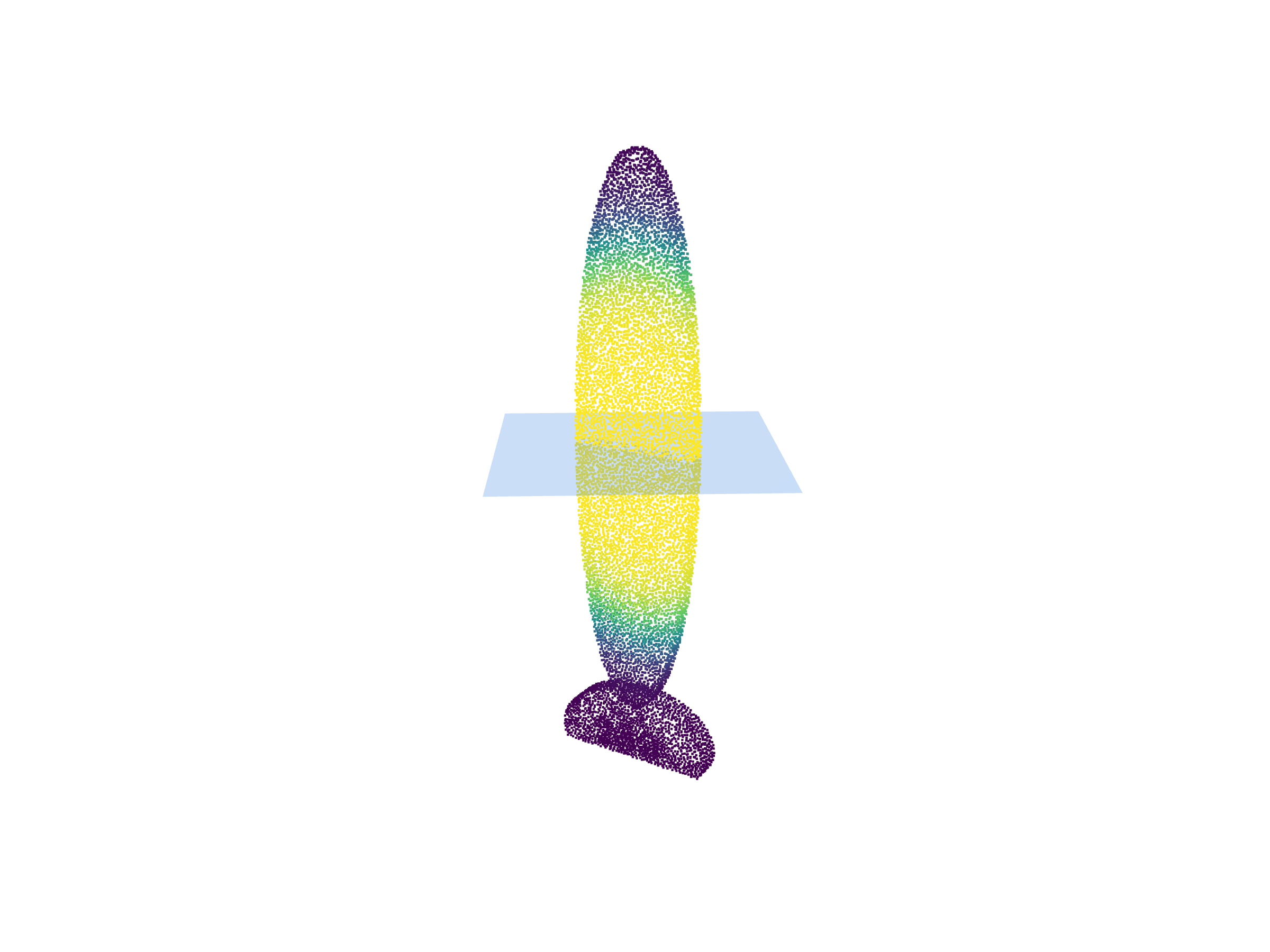}
      \comparisonpanel{0.890960}{0.214918}{0.128951}
        {635bp 317bp 755bp 272bp}
        {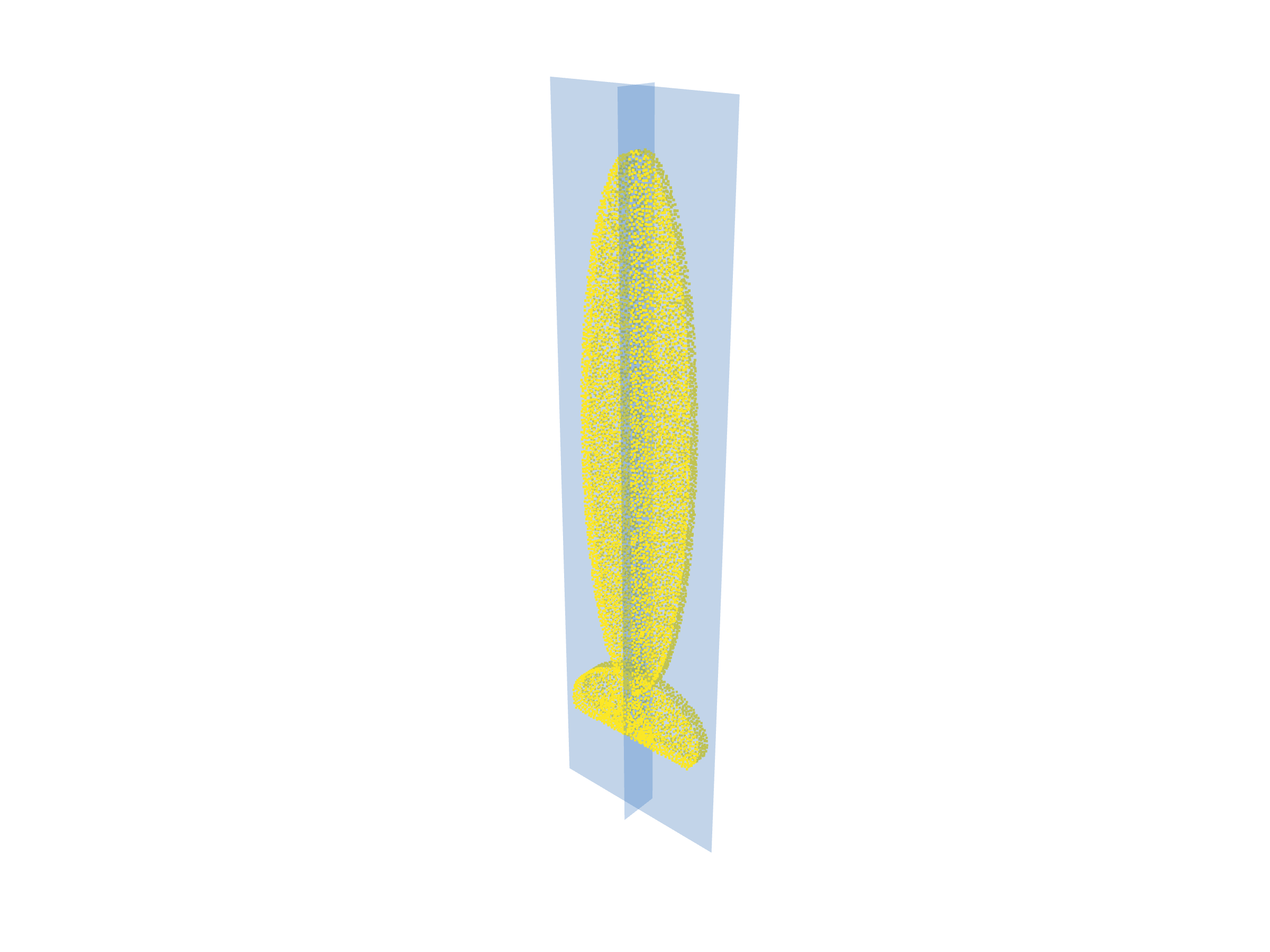}

      \comparisonpanel{0.775917}{0.075853}{0.128951}
        {635bp 317bp 755bp 272bp}
        {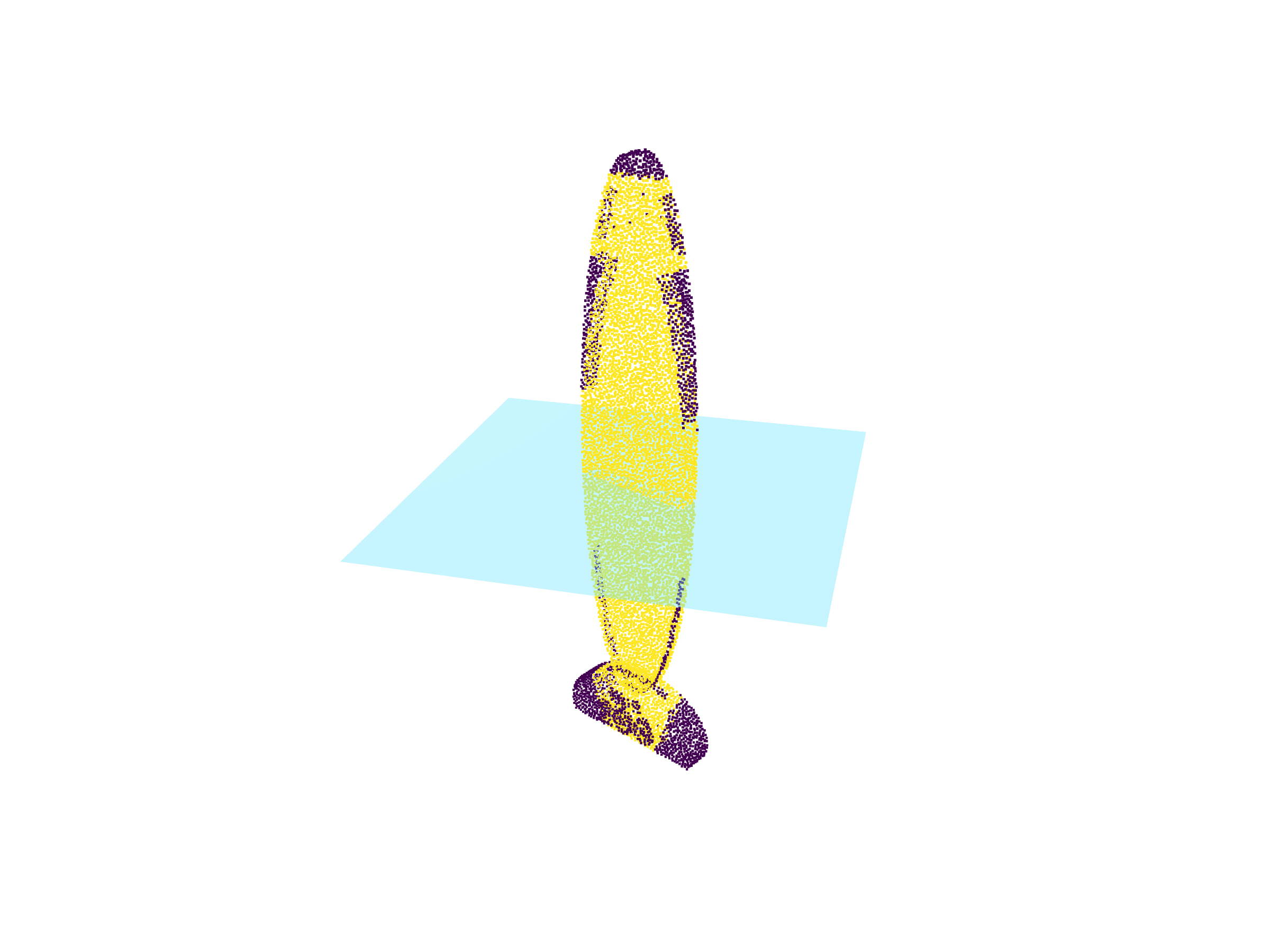}
      \comparisonpanel{0.890960}{0.075853}{0.128951}
        {635bp 317bp 755bp 272bp}
        {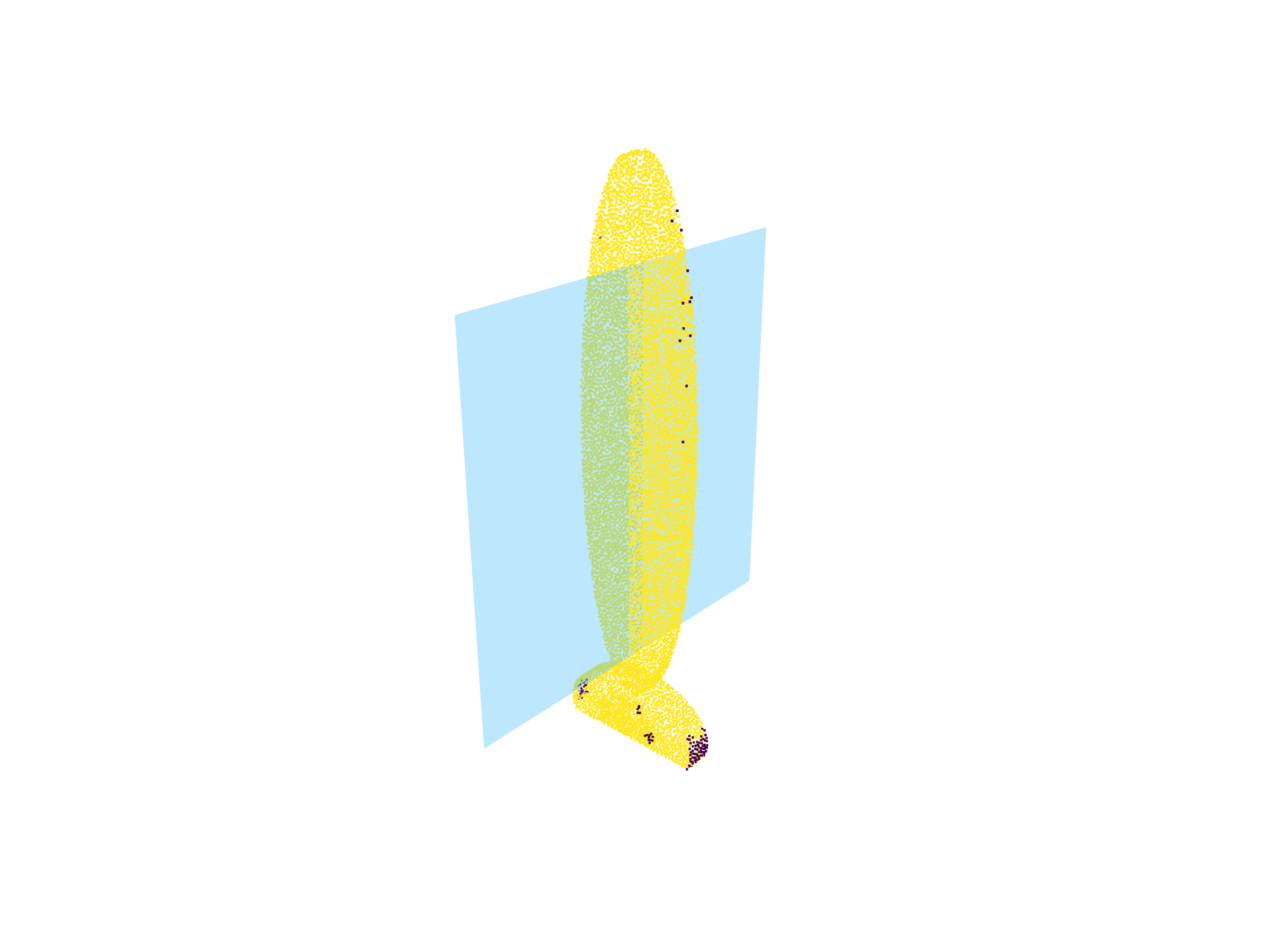}

      \draw[comparisondivider]
        (0.673198,0.279393) -- (0.673198,0.011378);

      \draw[comparisondivider]
        (0.006321,0.290771) -- (0.993679,0.290771);
    \end{tikzpicture}}
  \endgroup
  \caption{\textbf{Partial Symmetry on Points Clouds.} We show the input point cloud and results from out method and Je et al.~\cite{jeRobustSymmetryDetection2024}. The regions of validity of the detected symmetries are highlighted in yellow. Depending on the type of symmetry, we show detected reflection planes or axes of rotation. Je et al.~\cite{jeRobustSymmetryDetection2024} only detect reflective symmetries.}
  \label{fig:partial_symmetry_comparison}
\end{figure*}

%% file: sec/tables/comaprison_pcd_ours_langevin.tex
\begin{table*}
  \centering
  \small
  \caption{\textbf{Partial Symmetry from Point Clouds}. Quantitative comparison of our method and ablations. Je et al.~\cite{jeRobustSymmetryDetection2024} only detect reflective symmetries. Results are averaged over five seeds.}
  \label{tab:partial-symmetry-annotated}
  \setlength{\tabcolsep}{3pt}
  \resizebox{0.9\linewidth}{!}{\begin{tabular}{lc|cccc|cccc}
      \toprule
      & & \multicolumn{4}{c|}{Reflective Symmetries}
      & \multicolumn{4}{c}{Rotational Symmetries} \\
      Method & Time$\downarrow$
        & F@5$\uparrow$ & F@15$\uparrow$ & GD$\downarrow$ & IoU$\uparrow$
        & F@5$\uparrow$ & F@15$\uparrow$ & GD$\downarrow$ & IoU$\uparrow$ \\
      \midrule
      Je et al.~\cite{jeRobustSymmetryDetection2024} & 40m
        & $0.348 \pm 0.027$ & $0.369 \pm 0.024$ & $27.59 \pm 2.19$ & $0.356 \pm 0.008$
        & -- & -- & -- & -- \\
      Ours & \textbf{10m}
        & $\mathbf{0.430 \pm 0.028}$ & $\mathbf{0.434 \pm 0.030}$ & $\mathbf{14.28 \pm 2.40}$ & $\mathbf{0.403 \pm 0.024}$
        & $0.632 \pm 0.026$ & $0.640 \pm 0.029$ & $4.85 \pm 2.14$ & $0.426 \pm 0.016$ \\
      \midrule
      \multicolumn{10}{l}{\textit{Ablations}} \\
      w/o weight ramp & --
        & $0.407 \pm 0.013$ & $0.413 \pm 0.016$ & $14.94 \pm 2.04$ & $0.386 \pm 0.011$
        & $0.606 \pm 0.029$ & $0.619 \pm 0.032$ & $3.80 \pm 0.96$ & $0.416 \pm 0.008$ \\
      $\tau_{\text{region}}=0.025 \text{ (vs } 0.1)$ & --
        & $0.408 \pm 0.025$ & $0.413 \pm 0.023$ & $16.28 \pm 3.85$ & $0.418 \pm 0.013$
        & $0.608 \pm 0.024$ & $0.611 \pm 0.025$ & $6.54 \pm 1.08$ & $0.426 \pm 0.031$ \\
      \bottomrule
    \end{tabular}}
\end{table*}

%% file: sec/tables/compactness_recovery.tex
\begin{table}[t]
\centering
\caption{\textbf{Hierarchical Representation and Semantic Filtering.}
Compactness shows the number of symmetries at each stage. Recovery shows how many symmetries are recovered from the generators.
Semantic filtering with Qwen3.6-27B reports precision, recall, and F1 score (\%) on keep/discard annotations.}
\label{tab:hierarchy}
\small
\setlength{\tabcolsep}{3pt}
\resizebox{\columnwidth}{!}{\begin{tabular}{@{}c@{\hspace{6pt}}c@{\hspace{6pt}}c@{}}
\begin{tabular}[t]{@{}l|rrr@{}}
\toprule
\multicolumn{4}{c}{\textbf{Compactness}} \\
\midrule
Stage & Refl. & Rot. & Total \\
\midrule
Raw        & 587 & 297 & 884 \\
+Filtered  & 587 & 177 & 764 \\
+Merged    & 344 &  78 & 422 \\
+Inferred  & 344 &  97 & 441 \\
Generators & 198 &  79 & 277 \\
Expanded   & 339 & 114 & 453 \\
\bottomrule
\end{tabular}
&
\begin{tabular}[t]{@{}l|rrr@{}}
\toprule
\multicolumn{4}{c}{\textbf{Recovery}} \\
\midrule
Type & Ref. & Rec. & \% \\
\midrule
Refl. & 344 & 342 & 99.42 \\
Rot.  &  97 &  96 & 98.97 \\
\midrule
Total & 441 & 438 & 99.32 \\
\bottomrule
\end{tabular}
&
\begin{tabular}[t]{@{}l|rrr@{}}
\toprule
\multicolumn{4}{c}{\textbf{Semantic Filtering}} \\
\midrule
 & Prec.$\uparrow$ & Rec.$\uparrow$ & F1$\uparrow$ \\
\midrule
Keep    & 75.00 & 78.43 & 76.68 \\
Discard & 71.79 & 67.74 & 69.71 \\
\midrule
Mean    & 73.40 & 73.09 & 73.19 \\
\bottomrule
\end{tabular}
\end{tabular}}
\end{table}

%% file: sec/8_conclusions.tex
\section{Conclusion}
We presented an approach for 3D symmetry detection from first principles: a symmetry is a transformation that maps a shape onto itself. For global symmetry detection from a single image, we use synthetic renderings paired with complete geometry, which allows unsupervised training without symmetry annotations. For partial symmetries, our core idea is to jointly optimize symmetry transformations and their regions of validity, using superquadrics as a differentiable and compact parametrization of both. Paired with an image-to-3D method, our method is, to the best of our knowledge, the first to detect partial symmetries from a single image.

\mypar{Limitations \& Future Work.} The geometric criterion we used may detect symmetric spurious surface patches. Integrating semantic priors in the optimization is an interesting future direction. For partial detection from images, errors made by the image-to-3D model can lead to incorrect predictions. Exploring a feedforward model for unsupervised partial symmetry detection is also an interesting avenue for future work.

%% file: sec/X_suppl.tex
\clearpage
\setcounter{page}{1}
\maketitlesupplementary

\appendix

\section{Global Symmetry from an Image}

\subsection{Model Details}\label{supp:model_details_images}

\textbf{Efficient loss computation.} We compute the loss against complete point clouds of 10K points, subsampling the transformed points to 2K. This makes loss computation about $2\times$ faster, with less than $2\%$ difference in loss values.

\textbf{Encoders.} For training efficiency, we precompute and store the DINOv2 features for all the synthetic renderings.
We obtain camera-space pointmaps with VGGT-$\Omega$~\cite{wangVGGT2026}, since it provides better results than the available alternatives~\cite{wangVGGTVisualGeometry2025, Bochkovskii2024DepthPro, wangMoGeUnlockingAccurate2025, wang2025moge2}. For training, we align the predicted pointmap to the rendered depth using Umeyama's method. This places the pointmap and the complete point cloud used for the loss in a common coordinate frame. The aligned pointmap is then normalized inside the unit sphere. We use a ViT-L/16 pointmap encoder with a four-channel input containing the pointmap and the object mask, and an eight-layer Transformer decoder~\cite{vaswani2017attention}.

\subsection{Training Details}\label{supp:model_details_images}

\textbf{Dataset.} We train on objects taken from the highest quality partition of Objaverse++~\cite{lin2025objaverse++} that also have LVIS category annotations~\cite{gupta2019lvis}. We further use an LLM to filter categories that are unlikely to correspond to symmetric objects. We normalize each object to be centered at the world origin and fit within the unit sphere. For each object, we use Blender Cycles~\cite{blender} to produce $16$ renderings and depth maps from views sampled on a Fibonacci lattice over a sphere of radius $r=3.46$, ensuring uniform coverage of the object. In total, we train on $96$K renderings of $6$K objects, $16$ renderings for each object, which are randomly sampled during training.

\section{Partial Symmetry on a Point Cloud}
\subsection{Optimization Details}\label{supp:optimization_pcd}

\textbf{Initialization.} We normalize the point cloud to the unit sphere and initialize 16 primitives per symmetry type, with farthest-point centers, random orientations, scales sampled from $[0.3,0.6]$, and both shape parameters set to one. For point clouds obtained from TRELLIS.2~\cite{xiangNativeCompactStructured2025}, we use $\tau_{\text{eff}}=h^2$.

\textbf{Pruning.} We discard primitives with region size below $0.025$ or final error above $1.1$. For reflective symmetries, we further discard those with region size below $0.1$ after duplicate merging (Sec.~\ref{supp:hierarchy}). We also discard rotational symmetry detections whose radially projected points cover less than $60\%$ of the primitive's surface area.

\subsection{Hierarchical Symmetric Decomposition }\label{supp:hierarchy}
\begin{figure}
    \centering
    \parbox{0.24\linewidth}{\centering
        \textbf{Raw Detection}\\[2mm]
        \includegraphics[width=\linewidth, trim=500 0 500 0, clip]{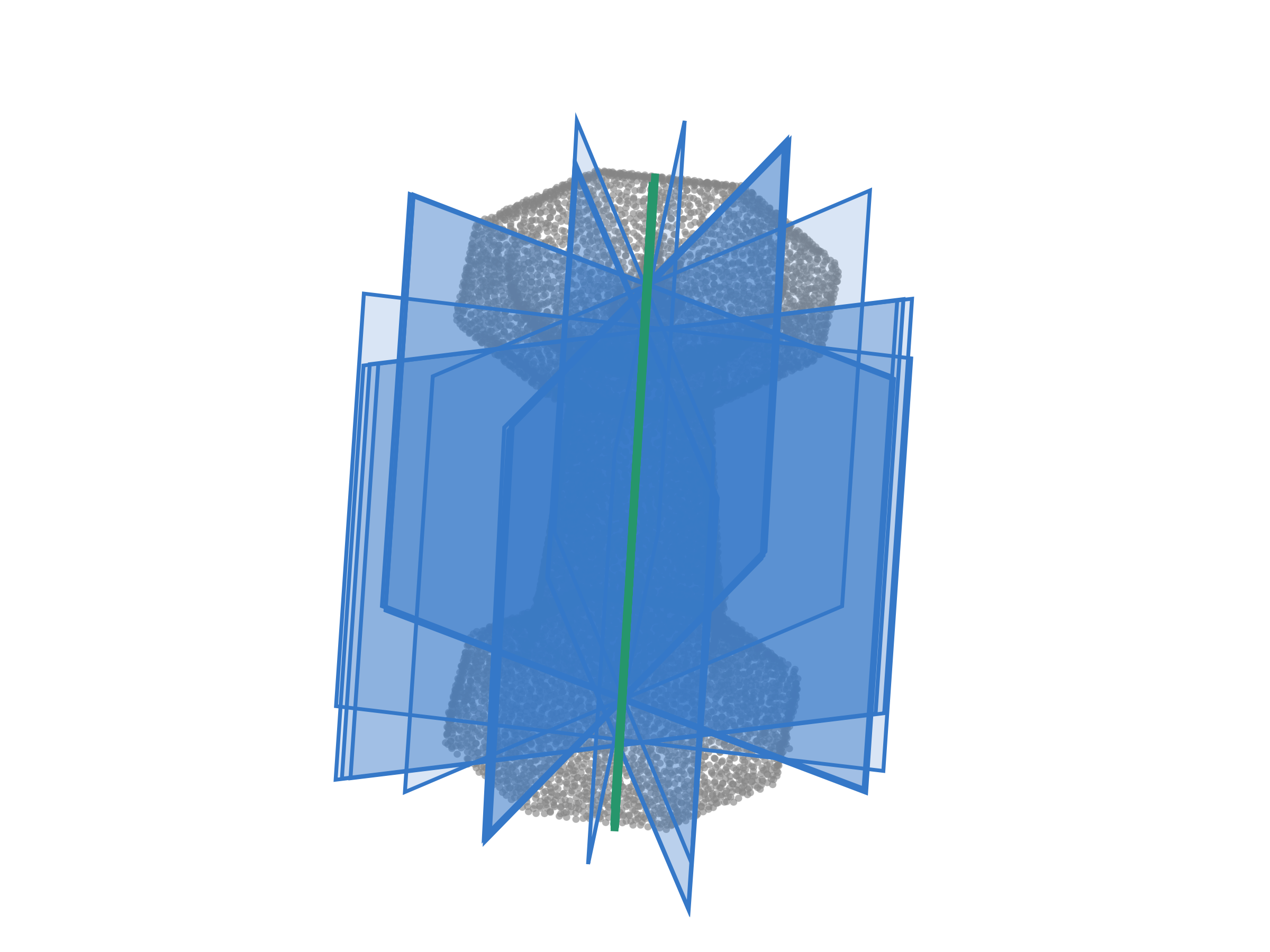}}
    \hfill
    \parbox{0.24\linewidth}{\centering
        \textbf{Generators}\\[2mm]
        \includegraphics[width=\linewidth, trim=500 0 500 0, clip]{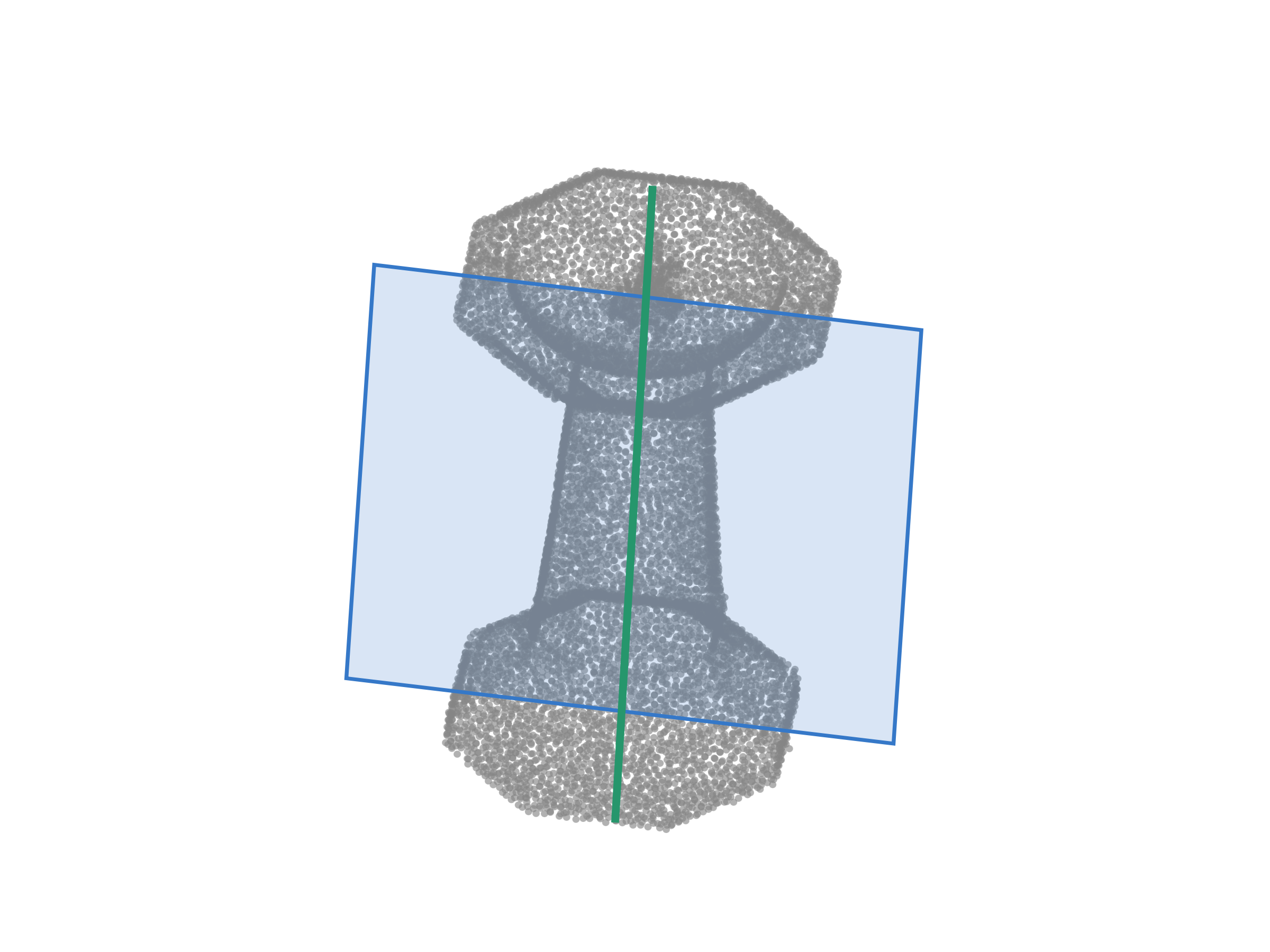}}
    \hfill
    \parbox{0.24\linewidth}{\centering
        \textbf{Axis}\\[2mm]
        \includegraphics[width=\linewidth, trim=500 0 500 0, clip]{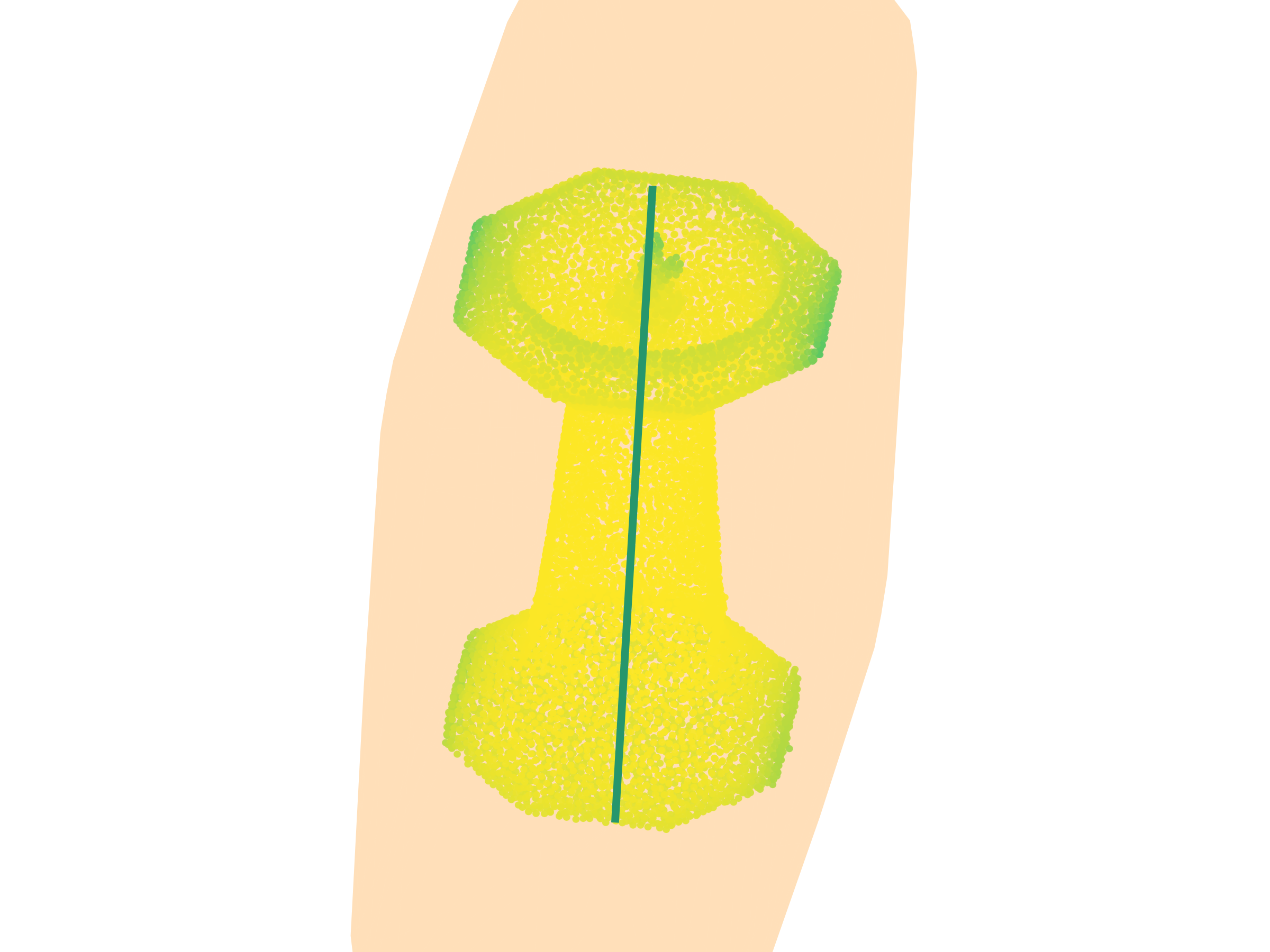}}
    \hfill
    \parbox{0.24\linewidth}{\centering
        \textbf{Planes}\\[2mm]
        \includegraphics[width=\linewidth, trim=500 0 500 0, clip]{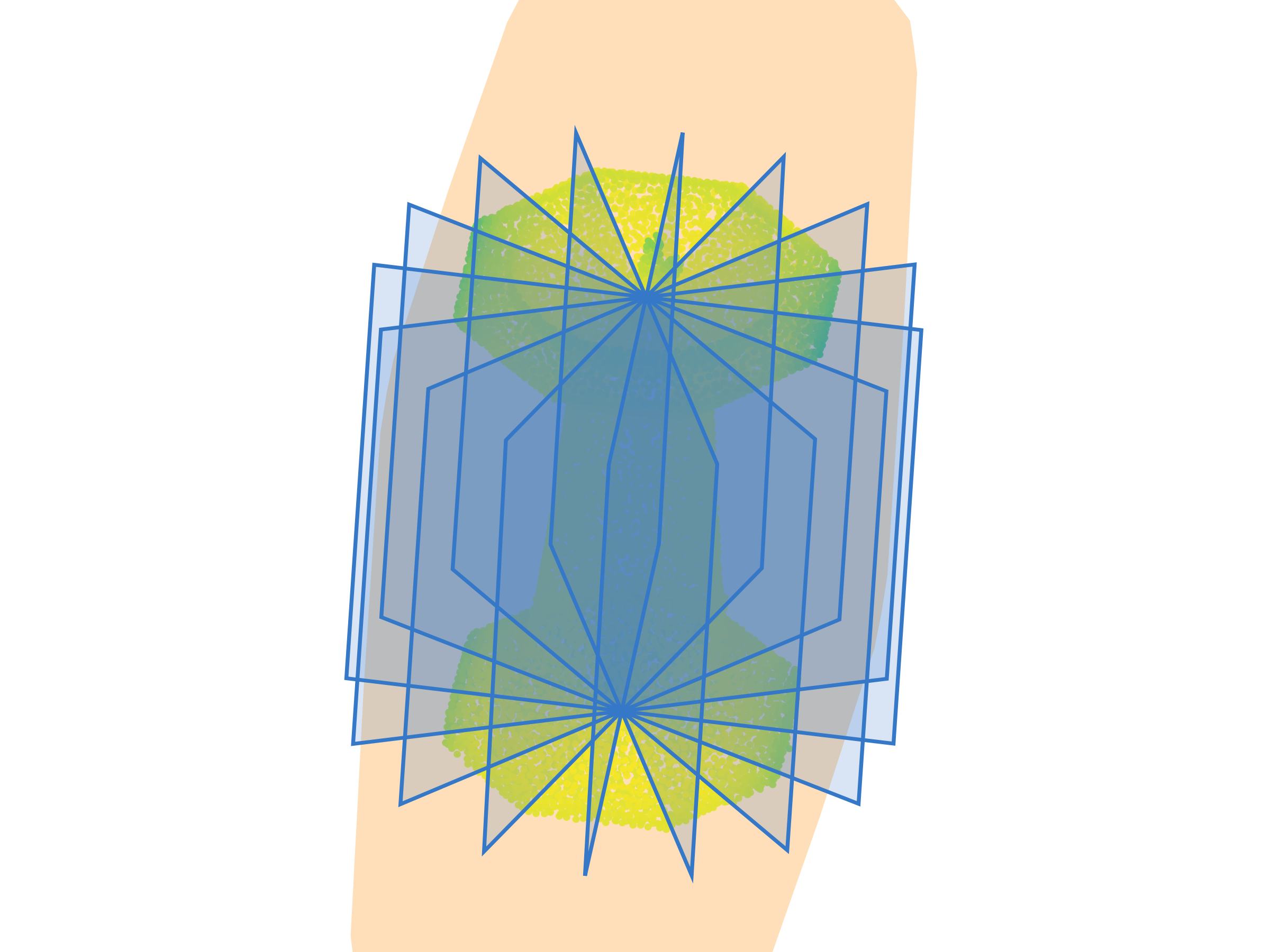}}

    \caption{\textbf{Hierarchical Symmetric Decomposition}. The raw detection is a rotation axis and 7 unique reflection planes. The minimal decomposition is then just the rotation axis and one plane. From them, all 8 planes of symmetry (including one that was not originally detected) can be recovered. }
    \includegraphics[
        width=\linewidth
    ]{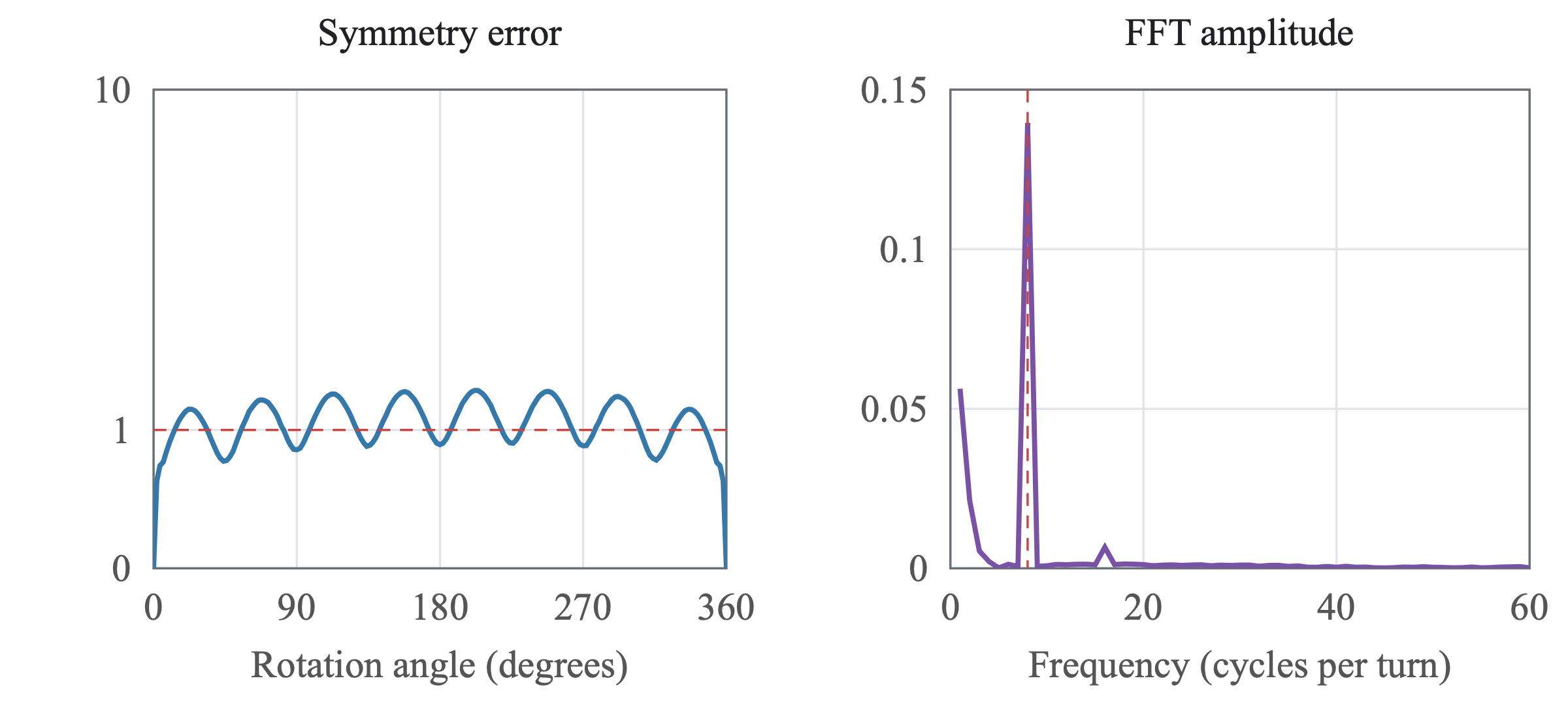}
    \caption{\textbf{Spectral Analysis.} A peak in the spectrum of the symmetry error classifies the rotation as a discrete $C_8$.}
    \label{fig:discrete-rotation-analysis}
\end{figure}

\textbf{Duplicate Merging.} We compare the overlap of the region of validity of two primitives as: 
\begin{equation}
\operatorname{IoU}(g_1,g_2) = \frac{\sum_{i=1}^N \min(\omega_{g_1,i},\omega_{g_2,i})}{ \sum_{i=1}^N \max(\omega_{g_1,i},\omega_{g_2,i})} \> .
\end{equation}

We merge two primitives of the same type when their point memberships have an IoU of at least $0.6$ and their geometric parameters are within a tolerance. The merged support is the pointwise maximum of the two.

A set of intersecting reflection planes along a common axis can be explained by a discrete rotation $C_n$ together with one reflection plane containing the axis (Fig.~\ref{fig:discrete-rotation-analysis}). When several reflection planes intersect along a common axis they imply a rotation about that axis. If the planes are arranged at regular angles, the rotation is discrete. We test candidate orders and keep the one that explains the most planes. A single rotation then explains all the intersecting planes.

We classify detected rotations as continuous or discrete rotations by sampling the symmetry error for the full range $[0, 2\pi)$ and computing its spectrum. A dominant frequency peak gives the order $n$ of the discrete rotation. Otherwise we classify the rotation as continuous.

\textbf{Hierarchy Counterpart Recovery.} We organize the primitives into a directed graph in which a parent $g_p$ points to a child $g_c$ if the support of $g_c$ is  contained in that of $g_p$. To test whether a primitive $g_1$ lies inside another $g_2$ we compute the the fraction of the support of $g_1$ covered by $g_2$:
\begin{equation}
\operatorname{Cov}(g_1 | g_2) = \frac{\sum_{i=1}^N \min(\omega_{g_1,i},\omega_{g_2,i})}{\sum_{i=1}^N \omega_{g_1,i} }   \> .
\end{equation}

The strict increase in mass prevents cycles, and a child may have several parents. For each parent $g_p$ with symmetry transformation $T$, we recover the counterparts of its children by applying $T$ to their geometry and transporting their membership to the corresponding region of $\pcd$. 

New instances are merged with existing ones as in duplicate removal, and we record the transformation that produced each of them. We repeat until no new instance appears.

\subsection{Evaluation}
\textbf{Region Growing.}\label{supp:eval_pcd}
To detect regions of validity for Je et al.~\cite{jeRobustSymmetryDetection2024} for each predicted reflection plane we identify points whose reflections have a distinct nearest neighbor within $2h$, where $h$ is the median nearest-neighbor spacing. We iteratively remove points whose reflected counterparts are outside this candidate set. We form a graph connecting nearby points and points paired by reflection. We keep the largest connected region including at least three points on each side of the plane and farther than $2h$ from it. The nearby-point graph connects each point to its 12 nearest neighbors  when they are within $3h$.

\textbf{Annotated Data.} Each partial symmetry is annotated with the parameters of a superquadric primitive (position, scales, shape) that delimits the region of interest, and planes and rotation axes of symmetry within the primitive. Ground-truth memberships weights are set to one inside the superquadric and zero outside. Superquadrics are only used as a convenience to annotate the data, instead of manually having to annotate each point to a region of validity.

\textbf{VLM Filtering.} For the semantic filtering experiments with Qwen3.6-27B~\cite{qwen36_27b} we use the text prompt:

\begin{quote}\small\itshape
``You are reviewing a partial symmetry detection on a point cloud. You receive four images of the same
object and the symmetry, your task is to decide whether to keep the detection or to discard it. Yellow indicates that a point belongs to the detected symmetry, blue that it doesn't
Keep detections whose support captures a meaningful geometric structure: an object part, an assembly of parts, or a substantial cross-section of such a structure. The support need not cover an entire component. Discard localized surface patches that capture only an arbitrary fragment of a larger structure. Small size alone is not a reason to discard.''
\end{quote}